\documentclass[10pt,twocolumn,letterpaper]{article}

\usepackage[pagenumbers]{cvpr} % To force page numbers, e.g. for an arXiv version

\usepackage{makecell} 
\usepackage{algorithm}
\usepackage{algpseudocode}
\usepackage{multirow}
\usepackage{paralist}
\usepackage{adjustbox}
\usepackage{bbding}
\usepackage{colortbl}

\definecolor{cvprblue}{rgb}{0.21,0.49,0.74}
\usepackage[pagebackref,breaklinks,colorlinks,allcolors=cvprblue]{hyperref}

\def\confName{CVPR}
\def\confYear{2027}

\title{GoLoIR: A Global-to-Local Image Restoration Agent with Closed-Loop Mixture-of-Skills Evolution}

\author{Qiyuan Guan \quad Xiang Chen \quad Jinshan Pan\thanks{Corresponding author.}\\
Nanjing University of Science and Technology\\
\url{https://github.com/guanqiyuan/GoLoIR}
}

\begin{document}
\maketitle

\begin{abstract}
Real-world image restoration often involves multiple degradations with distinct spatial distributions, while restoration operations continuously alter the residual degradation state.
Although image restoration agents can orchestrate specialized tools, coordinating restoration across spatial scales and composing reusable skills under evolving restoration states remain challenging.
To this end, we propose a Global-to-Local Image Restoration (GoLoIR) agent, which integrates cross-scale restoration with mixture-of-skills evolution.
Specifically, GoLoIR first performs global restoration to alleviate widespread degradations, followed by reassessment of the restored image to identify residual degradations and their affected regions for targeted local refinement.
For adaptive tool invocation, a mixture-of-skills evolution mechanism distills restoration trajectories into reusable skills, composes relevant skills according to the current restoration state, and updates them through execution feedback.
Together, these components establish a closed loop in which evolving restoration states guide tool invocation, while execution feedback drives skill evolution for subsequent tasks.
Extensive experiments on public benchmarks and real-world scenarios demonstrate the effectiveness and generalization capability of GoLoIR.
\end{abstract}

\vspace{-3mm}

\section{Introduction}
\label{sec:intro}

Real-world images often contain multiple degradations with distinct spatial distributions, such as global low illumination and localized rain streaks at night~\cite{guan2026rethinking}. 
Effective restoration requires determining both which operations to perform and where to apply them.
Moreover, each operation can alter the residual degradation state and the suitability of subsequent tools, requiring decisions to adapt as restoration progresses.

Image restoration (IR) agents integrate degradation perception, planning, and specialized tools~\cite{Restoreagent,AgenticIR,4KAgent,yu2026derain,xiong2026beyond,HybridAgent}.
Recent studies explore regional restoration and evolving experience~\cite{HybridAgent,causalagentir2026,skillir}.
Despite these advances, two questions remain: how to coordinate restoration operations across different spatial scales and how to compose reusable restoration skills according to changing degradation states.

\begin{figure}[t]
\centering
\begin{subfigure}{\linewidth}
    \centering
    \includegraphics[width=\linewidth]{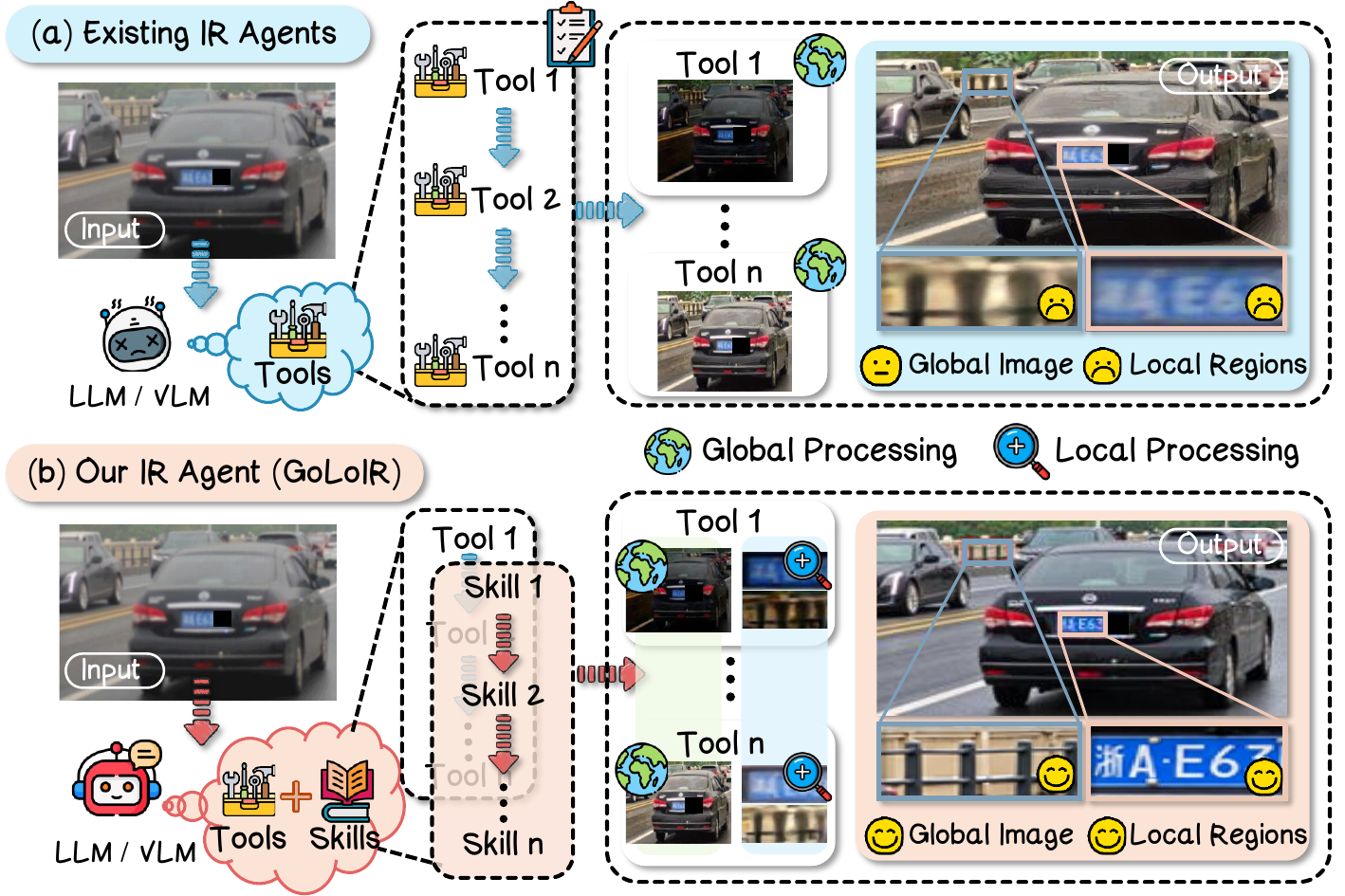}
    \label{fig1:image1}
\end{subfigure}
\vspace{-10mm}
\caption{Comparison of existing IR agents and our GoLoIR.
(a) Existing IR agents sequentially invoke tools for global processing, improving global quality but leaving local artifacts unresolved~(\textit{e.g.} 4KAgent).
(b) GoLoIR uses reusable skills throughout global-to-local processing, performing global restoration followed by residual degradation detection, cropping, refinement, and fusion to improve both overall image quality and local details.
Black overlays on license plates are added for privacy protection.
}
\label{fig:intro}
\vspace{-5mm}
\end{figure}

For images with both widespread and localized degradations, global restoration can alleviate widespread distortions but leave regional artifacts unresolved (see Figure~\ref{fig:intro}).
Although recent agents can select global or regional restoration operations, these decisions are made within a general restoration planning process~\cite{causalagentir2026}.
In other words, these operations are not explicitly organized into a subsequent local refinement stage based on the residual degradations produced by global restoration.
Such coordination is important because global restoration alters the image state, and the regions requiring further correction may differ from those identified initially.
These insights motivate us to develop a global-to-local workflow that reassesses the restored image and selectively refines regions where degradations persist.

%-------------------------------------------------------------------------
%-------------------------------------------------------------------------

The evolving restoration state also complicates how agents reuse accumulated experience.
Existing agents have explored trajectory memory, causal reasoning, and evolving restoration skills~\cite{AgenticIR,Restorer1,skillir,sear2026}.
However, retrieving past experience or individual skills does not necessarily determine how multiple relevant skills should be composed for the current restoration state.
For images with multiple interacting degradations, skills may provide complementary guidance, while their applicability and combinations can change as restoration progresses.
Thus, effective tool invocation requires selecting and composing relevant skills and refining their future use based on execution feedback.
These considerations motivate us to develop a skill composition and evolution mechanism that adapts reusable skills to changing restoration states through execution feedback.

To address these challenges, we propose GoLoIR, an image restoration agent that integrates a global-to-local execution workflow with a mixture-of-skills evolution mechanism.
Specifically, GoLoIR first performs global restoration to alleviate widespread degradations and then reassesses the restored image to identify residual degradations and their affected regions.
Based on this updated image state, the agent selectively refines regions where degradations persist, avoiding unnecessary operations on already restored regions.
For tool invocation, the mixture-of-skills evolution mechanism distills successful and unsuccessful restoration trajectories into reusable skills, organizes their relationships in a structured skill graph, selects and composes relevant skills according to the current restoration state, and refines their future use through execution feedback.
Together, these two components establish a closed-loop framework in which evolving restoration states guide skill composition and tool invocation, while execution feedback drives skill evolution to improve subsequent restoration decisions.
Extensive experiments on public benchmarks and real-world scenarios show the effectiveness of GoLoIR in restoring images with complex degradations.

The main contributions are summarized as follows:
\begin{compactitem}

\item We propose GoLoIR, a global-to-local image restoration agent that reassesses residual degradations after global restoration and selectively refines affected regions, coordinating restoration across scales.

\item We introduce a mixture-of-skills evolution mechanism that composes reusable skills for evolving restoration states and updates them via feedback, forming a closed loop between task execution and tool invocation.

\item We demonstrate GoLoIR's effectiveness through extensive experiments, showing generalization across public datasets and challenging real-world scenarios.

\end{compactitem}

\section{Related Work}
\label{sec:related}

{\flushleft\textbf{Image restoration agents}.}
The emergence of multimodal large language models (MLLMs) has enabled image restoration agents to autonomously analyze degradations and coordinate specialized restoration tools.
For training-free restoration agents, RestoreAgent~\cite{Restoreagent} introduced MLLMs into autonomous image restoration by integrating degradation assessment, task planning, model selection, and execution.
Following this direction, subsequent approaches~\cite{AgenticIR,Q-agent,MAIR,4KAgent,kong2026harnessir} further explored reflection, quality-aware reasoning, multi-agent collaboration, and recursive execution to improve restoration decisions without explicitly learning a tool-calling policy.
For trainable restoration agents, recent studies~\cite{Jarvisir,Restorer1,zhu2026opera,Tiragent} optimize restoration-oriented decision policies through supervised fine-tuning, preference alignment, or reinforcement learning, thereby reducing heuristic scheduling and redundant tool exploration.
More recently, HybridAgent~\cite{HybridAgent} combines fast, slow, and feedback agents and introduces mixed-distortion restoration to alleviate error propagation caused by sequential processing.
Although these methods improve degradation perception, restoration planning, and execution efficiency, existing agents mainly conduct restoration at the whole-image level.
When residual degradations are localized, repeatedly processing the entire image may unnecessarily modify well-restored regions and further accumulate restoration errors.
Different from these methods, GoLoIR first performs global restoration and then identifies unresolved regions for local correction, forming a global-to-local restoration process.

%-------------------------------------------------------------------------
\begin{figure*}[t]
	\centering
	\includegraphics[width=1.0\textwidth]{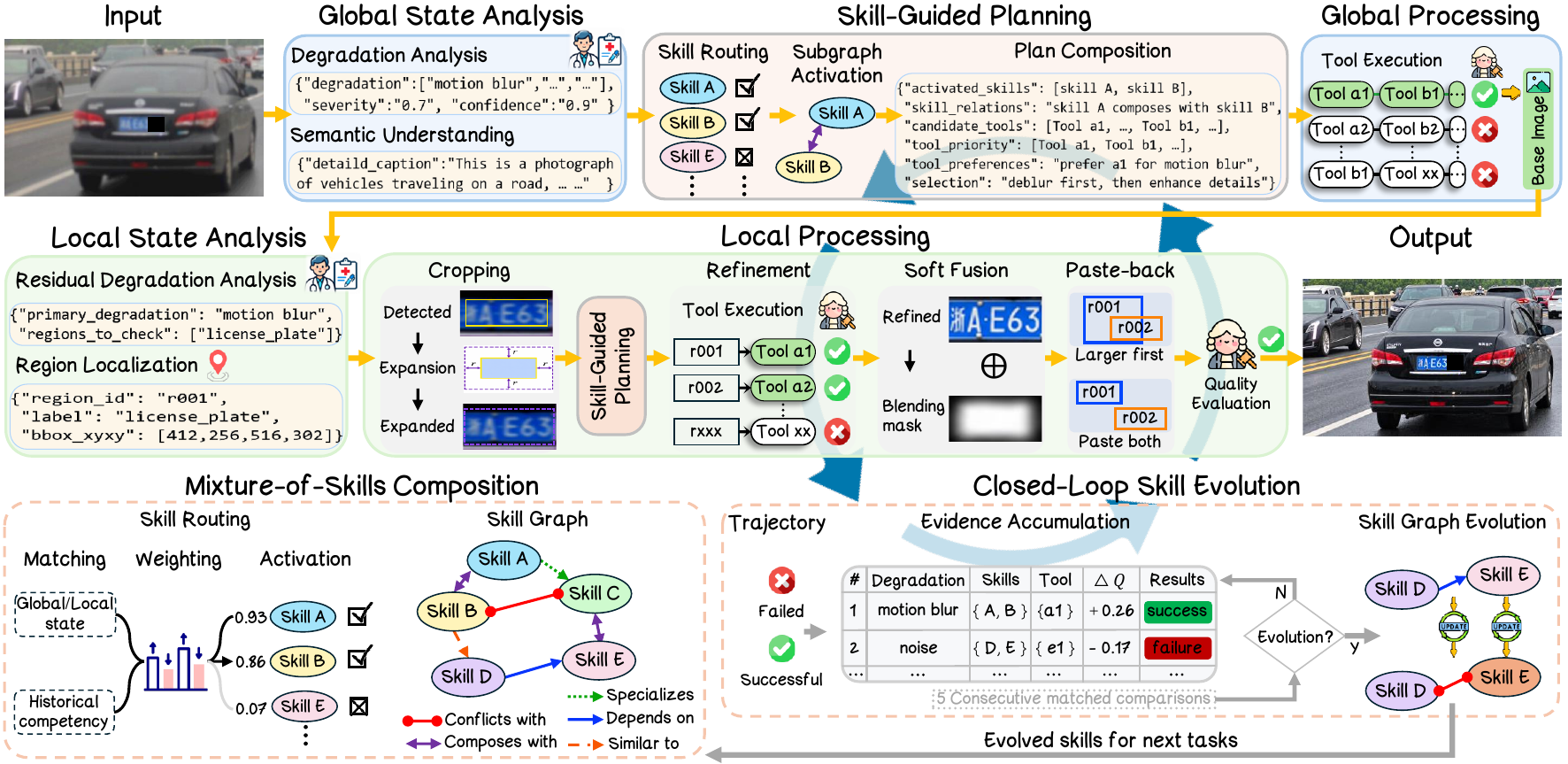}
	\vspace{-6mm}
	\caption{Overview of the proposed GoLoIR framework. GoLoIR first analyzes the input degradation state and performs skill-guided global restoration through state-aware skill routing, subgraph activation, and plan composition. It then reassesses residual degradations and selectively restores affected regions through detection, cropping, refinement, and fusion. Meanwhile, successful and failed restoration trajectories are accumulated as evidence to conditionally evolve the skill graph, enabling adaptive skill composition for subsequent tasks.}
	\label{fig:network}
	\vspace{-4mm}
\end{figure*}
%-------------------------------------------------------------------------

\vspace{-3mm}

{\flushleft\textbf{Loop engineering}.}
Loop engineering improves agent behavior by integrating execution, evaluation, and feedback into an iterative process, enabling agents to assess intermediate outcomes, identify ineffective actions, and adapt subsequent decisions for more reliable task completion~\cite{gou2024critic,shinn2023reflexion}.
Madaan et al.~\cite{madaan2023self} introduced self-refine to iteratively improve model outputs through self-generated feedback, while Shinn et al.~\cite{shinn2023reflexion} exploited verbal feedback for iterative decision refinement.
In image restoration, Zhu et al.~\cite{AgenticIR} incorporated reflection and rescheduling into AgenticIR, while Zuo et al.~\cite{4KAgent} developed a recursive execution and reflection mechanism for progressive restoration.
More recently, Chen et al.~\cite{RAR} further integrated restoration and quality assessment into an iterative restore, assess, and repeat process.
Existing feedback loops mainly serve to refine the current output or trigger re-execution within the same instance.
In contrast, we establish a closed-loop restoration process by feeding restoration outcomes into skill evolution, benefiting both current and future restoration tasks.

\vspace{-3mm}
{\flushleft\textbf{Skill evolution}.}
Skill evolution enables agents to distill reusable capabilities from past trajectories, including workflow extraction, executable-skill refinement, and graph-structured skill composition~\cite{mi2026skillpro,skillgraph2026,alzubi2026evoskill,bai2026skilldag,jiang2026xskill}.
In image restoration, recent studies have begun to exploit accumulated experience or evolving memory for adaptive restoration~\cite{sear2026,causalagentir2026}.
Zhuang et al.~\cite{zhuang2026evoir} continuously updated restoration experience from accumulated trajectories, while Shao et al.~\cite{skillir} constructed scene-aware skills from verified action outcomes for adaptive tool use. 
In this work, we introduce mixture-of-skills evolution, which organizes reusable image restoration skills through a structured graph and continuously refines their composition and relationships based on successful and failed trajectories.

\section{Proposed Method}
\label{sec:method}
As illustrated in Figure~\ref{fig:network}, GoLoIR restores an image globally, selectively refines regions with residual degradations, and integrates the refined regions through global--local fusion.
A mixture-of-skills (MoS) mechanism selects and composes experience-based guidance at both scales as degradation states change, while accumulated feedback evolves skills for subsequent tasks.

\subsection{Global-to-local restoration workflow}

{\flushleft\textbf{Global restoration}.}
Given a degraded image $I_0\in\mathbb{R}^{H\times W\times3}$ and restoration tools $\mathcal{T}=\{T_k\}_{k=1}^{K}$, GoLoIR estimates the initial state $\mathbf{s}_0=(\Phi_{\mathrm{deg}}(I_0),\Phi_{\mathrm{sem}}(I_0))$, where $\Phi_{\mathrm{deg}}(\cdot)$ assesses degradation types, severity, and confidence, and $\Phi_{\mathrm{sem}}(\cdot)$ extracts scene semantics.
The current skill graph $\mathcal{G}$ guides global planning and tool execution:
\begin{equation}
\label{eq:global_restoration}
\pi_g=\operatorname{MoS}(\mathbf{s}_0,g;\mathcal{G}),\quad
I_g=\operatorname{Exec}_{\eta}(I_0,\pi_g;\mathcal{T}),
\end{equation}
where $g$ denotes the global restoration stage, $\operatorname{MoS}(\cdot)$ selects and composes skills to generate the plan $\pi_g$, and $\operatorname{Exec}_{\eta}(\cdot)$ executes the plan using tools in $\mathcal{T}$ to produce the globally restored image $I_g$.
Here, $\eta\in\{0,1\}$ controls additional path exploration for skill evolution.

\vspace{-2mm}

{\flushleft\textbf{Local refinement}.}
Since global operations alter the remaining degradation state and may leave localized artifacts, GoLoIR reassesses $I_g$ to obtain the updated state $\mathbf{s}_g=(\Phi_{\mathrm{deg}}(I_g),\Phi_{\mathrm{sem}}(I_g))$.
Residual analysis identifies remaining degradations, while semantic prompts guide open-vocabulary localization $\Lambda$, yielding candidate boxes $\mathcal{B}=\Lambda(I_g;\mathbf{s}_g)=\{B_j\}_{j=1}^{J}$, where $B_j$ denotes the $j$-th bounding box among $J$ detected regions.
Each box is expanded to $\bar{B}_j$, from which a context-preserving patch $P_j=\operatorname{Crop}(I_g,\bar{B}_j)$ is extracted.
For regions with residual degradations, local assessment $\Phi_{\ell}(\cdot)$ estimates the patch-level state $\mathbf{s}_j=\Phi_{\ell}(P_j;\mathbf{s}_g)$ to guide skill-based refinement:
\begin{equation}
\label{eq:local_restoration}
\pi_j=\operatorname{MoS}(\mathbf{s}_j,\ell;\mathcal{G}),\quad
\widehat{P}_j=\operatorname{Exec}_{\eta}(P_j,\pi_j;\mathcal{T}),
\end{equation}
where $\ell$ denotes the local restoration stage, $\pi_j$ is the local restoration plan, and $\widehat{P}_j$ is the refined patch.
Only patches with positive local quality gains are retained for subsequent global--local fusion, so undamaged or adequately restored content is not unnecessarily modified.

\vspace{-1mm}

{\flushleft\textbf{Global--local fusion}.}
To preserve the global result outside each selected region and avoid visible patch boundaries, we blend each refined patch with its original content:
\begin{equation}
\label{eq:soft_fusion}
P_j^b=(1-M_j)\odot P_j+M_j\odot\widehat P_j,
\end{equation}
where $P_j^b$ denotes the blended patch, $M_j$ is a feathered spatial mask with $M_j\in[0,1]^{h_j\times w_j}$, $h_j$ and $w_j$ denote the patch height and width, and $\odot$ denotes element-wise multiplication.
Let $\mathcal{F}(I_g,\sigma)$ denote sequential paste-back of the blended patches into $I_g$ following the order $\sigma$.
For $L$ retained patches, we enumerate all orders when $L<6$; otherwise, patches are pasted from large to small, reducing the risk that a later large patch overwrites smaller refinements.
For $L\geq1$, the final output is selected by evaluating the full-image quality across different patch fusion orders, which is defined as follows:
\begin{equation}
\label{eq:global_local_fusion}
\sigma^*=\arg\max_{\sigma\in\Omega_L}Q(\mathcal{F}(I_g,\sigma)),\quad
I_{\mathrm{out}}=\mathcal{F}(I_g,\sigma^*),
\end{equation}
where $\Omega_L$ contains all permutations for $L<6$ or only the area-descending order for $L\geq6$, and $\sigma^*$ denotes the selected order.
Here, $I_{\mathrm{out}}$ is the final restored image, with $I_{\mathrm{out}}=I_g$ if $L=0$.
$Q(\cdot)$ denotes a no-reference image quality evaluator.
Evaluation is performed on the entire fused image, rather than independently optimizing each patch.

\subsection{Mixture-of-skills composition}

{\flushleft\textbf{Skill organization}.}
Unlike tools that modify images, skills encode reusable decision knowledge distilled from historical trajectories.
Each skill $\kappa_i$ maintains stage-specific knowledge, represented as $\kappa_i=\{\kappa_i^m=(c_i^m,a_i^m,o_i^m)\}_{m\in\{g,\ell\}}$, where $c_i^m$, $a_i^m$, and $o_i^m$ denote applicable degradation conditions, tool-use guidance, and observed outcomes at stage $m$, respectively.
Skills form a typed graph $\mathcal{G}=(\mathcal{V},\mathcal{E},\tau)$, where $\mathcal{V}=\{\kappa_i\}_{i=1}^{N}$ contains $N$ skill nodes, $\mathcal{E}$ denotes relational edges, and $\tau$ assigns five relation types: \texttt{specializes}, \texttt{depends\_on}, \texttt{composes\_with}, \texttt{similar\_to}, and \texttt{conflicts\_with}.
These relations capture specialization, prerequisites, complementarity, similarity, and incompatibility, enabling relation-aware skill composition for global and local restoration planning.

{\flushleft\textbf{Skill routing}.}
For state $\mathbf{s}$ at stage $m\in\{g,\ell\}$, MoS scores each skill using degradation compatibility and historical competency, which is defined as follows:
\begin{equation}
\label{eq:skill_routing}
\begin{aligned}
w_i^m &= h_i^m\!\sum_{d\in\mathcal{D}(\mathbf{s})}
 p_d\,\operatorname{Match}((d,v_d),c_i^m),\\
\mathcal{S}_m &= \operatorname{Activate}_{\mathcal{G}}
 \big(\operatorname{TopK}(\{w_i^m\}_{i=1}^{N})\big),
\end{aligned}
\end{equation}
where $\mathcal{D}(\mathbf{s})$ denotes the detected degradation set, $p_d$ and $v_d$ are the confidence and severity of degradation $d$, and $h_i^m$ is the stage-specific historical competency.
Here, $\operatorname{Match}(\cdot)$ measures condition compatibility, and $w_i^m$ denotes the resulting skill score.
$\operatorname{TopK}(\cdot)$ selects the highest-scoring skill indices, while $\operatorname{Activate}_{\mathcal{G}}(\cdot)$ adjusts the selected skills based on graph relations to obtain the activated skill set $\mathcal{S}_m$.
The resulting subgraph guides planning at the current stage.

\vspace{-2mm}
{\flushleft\textbf{Skill-guided planning}.}
The activated subgraph $\mathcal{G}_m=\mathcal{G}[\mathcal{S}_m]$ is composed into $\pi_m=\operatorname{Compose}(\mathbf{s},\mathcal{G}_m;\mathcal{T})$, where $\operatorname{Compose}(\cdot)$ integrates skill guidance and graph relations to generate the MoS plan used in Eqs.~\eqref{eq:global_restoration} and~\eqref{eq:local_restoration}.
The plan specifies activated skills and relations, candidate tools, their priorities and preferences, and execution order.
Unlike direct tool matching, it integrates guidance from several related skills.
For an image or patch $X$, $\operatorname{Exec}_{\eta}(X,\pi_m;\mathcal{T})=\mathcal{T}_{\mathbf a_\eta}(X)$, where $\mathcal{T}_{\mathbf a}$ sequentially applies tools along an ordered path $\mathbf a$, determined by
\begin{equation}
\label{eq:skill_guided_execution}
\mathbf a_\eta=\begin{cases}
\mathbf a_{\pi_m}, & \eta=0,\\
\displaystyle\arg\max_{\mathbf a\in\mathcal C(\pi_m)}
 Q(\mathcal T_{\mathbf a}(X)), & \eta=1,
\end{cases}
\end{equation}
where $\mathbf a_{\pi_m}$ denotes the preferred path and $\mathcal C(\pi_m)$ is the set of candidate paths formed by combining alternative tools for each detected degradation under the planned execution order.
Each candidate represents a complete tool sequence rather than an independently scored tool.
Thus, disabling evolution avoids additional path exploration, whereas enabling it evaluates alternatives, selects the highest-scoring result, and retains comparative evidence.

%-------------------------------------------------------------------------
\begin{table*}[t]
\renewcommand\arraystretch{1.2}
\caption{Comparison of quantitative results on the MiO100 dataset~\cite{AgenticIR}. \textbf{Bold} and \underline{underline} indicate the best and second-best results.}
\vspace{-2mm}
\resizebox{\linewidth}{!}{
\begin{tabular}{cl|ccccc|ccccc|ccccc}
\toprule
\multicolumn{2}{c|}{\multirow{2}{*}{Methods}} & \multicolumn{5}{c|}{Group A~(Two Concurrent Degradations)}            & \multicolumn{5}{c|}{Group B~(Two Concurrent Degradations)}            & \multicolumn{5}{c}{Group C~(Three Concurrent Degradations)}             \\
\multicolumn{2}{c|}{}                         & PSNR$\uparrow$ & SSIM$\uparrow$ & LPIPS$\downarrow$ & MUSIQ$\uparrow$ & NIQE$\downarrow$ & PSNR$\uparrow$ & SSIM$\uparrow$ & LPIPS$\downarrow$ & MUSIQ$\uparrow$ & NIQE$\downarrow$ & PSNR$\uparrow$ & SSIM$\uparrow$ & LPIPS$\downarrow$ & MUSIQ$\uparrow$ & NIQE$\downarrow$ \\ \hline
\multicolumn{1}{c|}{\multirow{8}{*}{\rotatebox{90}{All-in-One Models}}} & PromptIR~\cite{potlapalli2023promptir}      & 19.7827 & 0.6034 & 0.4247 & 47.3079 & 6.6803 & 18.6889 & 0.6456 & 0.3597 & 51.2364 & 5.7913 & 19.1698 & 0.5346 & 0.5559 & 38.4582 & 8.4686         \\
\multicolumn{1}{c|}{}                            & MiOIR~\cite{kong2024towards}         & 19.6565 & 0.6225 & 0.4052 & 49.5431 & 6.8037 & 18.9980 & \underline{0.6619} & 0.3510 & 53.5196 & 5.7121 & 18.6145 & 0.5396 & 0.5646 & 38.1955 & 8.6180         \\
\multicolumn{1}{c|}{}                            & DA-CLIP~\cite{luo2025controlling}       & 19.1823 & 0.5835 & 0.4409 & 48.8452 & 6.8367 & 18.2355 & 0.5939 & 0.4154 & 52.2649 & 6.2635 & 18.2537 & 0.4793 & 0.6273 & 38.4073 & 9.1106         \\
\multicolumn{1}{c|}{}                            & InstructIR~\cite{conde2024high}    & 19.2718 & 0.6118 & 0.4040 & 49.7933 & 6.5035 & 19.4056 & 0.6169 & 0.4012 & 55.7971 & 6.2441 & 18.7711 & 0.5206 & 0.5698 & 39.4459 & 7.9657         \\
\multicolumn{1}{c|}{}                            & AutoDIR~\cite{jiang2024autodir}       & 19.0384 & 0.6135 & 0.4348 & 48.1896 & 6.6626 & 19.0522 & 0.6431 & 0.3986 & 50.1471 & 6.2825 & 17.5356 & 0.5184 & 0.5788 & 39.2008 & 7.9167         \\
\multicolumn{1}{c|}{}                            & AdaIR~\cite{cui2024adair}         & 19.1020 & 0.6070 & 0.4193 & 48.4558 & 6.5387 & 18.8395 & 0.6506 & 0.3593 & 51.5145 & 5.7443 & \underline{19.3773} & \underline{0.5473} & 0.5572 & 38.4473 & 8.1273         \\
\multicolumn{1}{c|}{}                            & FoundIR~\cite{li2025foundir}       & 19.2523 & 0.5950 & 0.4608 & 46.6250 & 6.7794 & 19.0796 & 0.5935 & 0.4760 & 47.5173 & 6.1713 & 18.2258 & 0.4785 & 0.6518 & 36.9119 & 8.1260         \\
\multicolumn{1}{c|}{}                            & FoundIRv2~\cite{chen2026foundir}     & 18.4655 & 0.5850 & 0.3212 & 55.9112 & 5.0093 & 18.7100 & 0.5920 & 0.3311 & 58.2566 & 4.9369 & 17.4082 & 0.4948 & 0.4285 & 55.9410 & 5.2946         \\ \hline
\multicolumn{1}{c|}{\multirow{5}{*}{\rotatebox{90}{Agents}}}      & AgenticIR~\cite{AgenticIR}     & \underline{20.3348} & \textbf{0.6662} & 0.3036 & 60.7656 & 5.2634 & \textbf{20.5013} & \textbf{0.6908} & \underline{0.2896} & 60.6735 & 5.1458 & 19.1590 & \textbf{0.5490} & \underline{0.4235} & 52.3681 & 6.2955         \\
\multicolumn{1}{c|}{}                            & JarvisIR~\cite{Jarvisir}      & 16.0594 & 0.5724 & 0.4385 & \underline{64.6378} & 5.7343 & 15.8240 & 0.5707 & 0.4383 & \underline{65.6021} & 5.8662 & 15.4349 & 0.5127 & 0.5059 & \underline{58.0147} & 5.5199         \\
\multicolumn{1}{c|}{}                            & 4KAgent~\cite{4KAgent}       & 19.7020 & 0.6224 & \underline{0.3019} & 63.1903 & \underline{4.2952} & 19.2433 & 0.6286 & 0.3017 & 62.6852 & \underline{4.2623} & 18.1325 & 0.5045 & 0.4271 & 55.5584 & \underline{4.6569}         \\
\multicolumn{1}{c|}{}                            & RAR~\cite{RAR}           & 19.0428 & 0.5475 & 0.4796 & 57.2371 & 6.0521 & 19.4579 & 0.5571 & 0.4797 & 56.8505 & 5.9320 & 18.3123 & 0.5172 & 0.4901 & 56.3125 & 6.3156         \\  \rowcolor{gray!20}
\multicolumn{1}{c|}{}                            & GoLoIR (Ours) & \textbf{20.9924} & \underline{0.6438} & \textbf{0.2625} & \textbf{68.3436} & \textbf{4.0167} & \underline{20.2349} & 0.6511 & \textbf{0.2554} & \textbf{68.8334} & \textbf{3.8792} & \textbf{19.4075} & 0.5358 & \textbf{0.3564} & \textbf{66.0023} & \textbf{3.9671}         \\ \bottomrule
\end{tabular}
}
\vspace{-3mm}
\label{Tab:MiO100}
\end{table*}

%-------------------------------------------------------------------------
\begin{figure*}[t]
    \centering
    \captionsetup[subfigure]{font=footnotesize}

    % ================= First Row =================
    \begin{subfigure}[t]{0.165\textwidth}
        \centering
        \includegraphics[width=\linewidth]{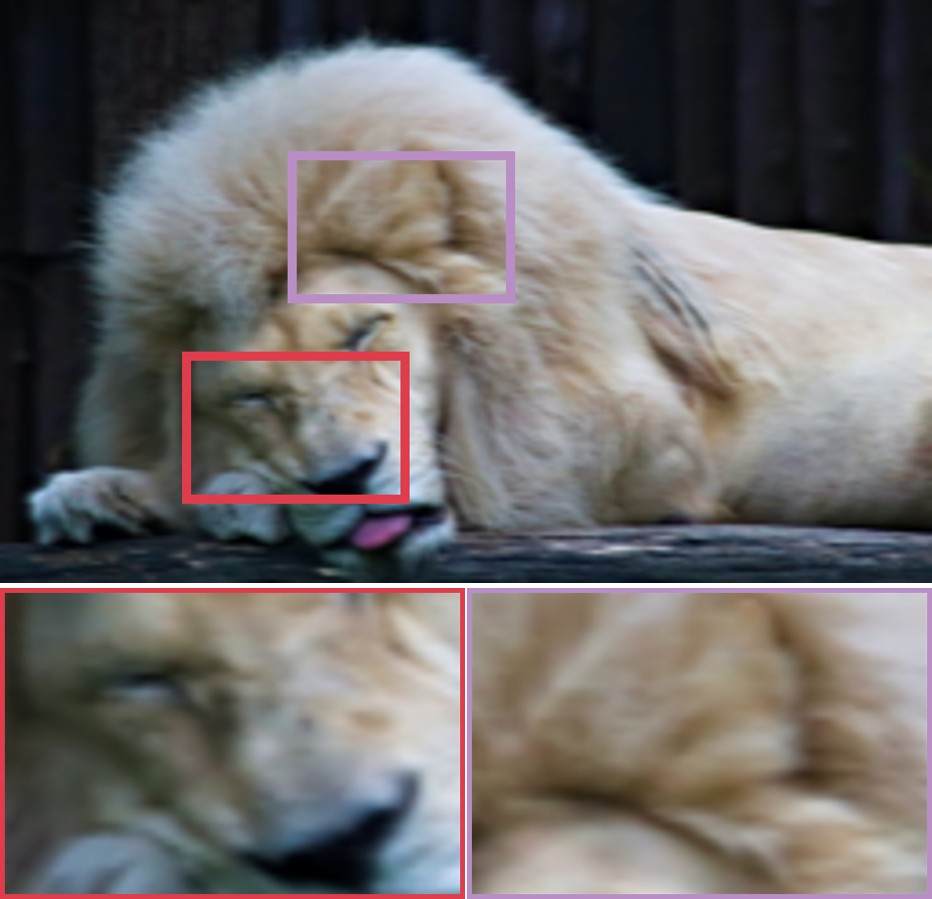}
        \caption{LQ}
    \end{subfigure}\hfill
    \begin{subfigure}[t]{0.165\textwidth}
        \centering
        \includegraphics[width=\linewidth]{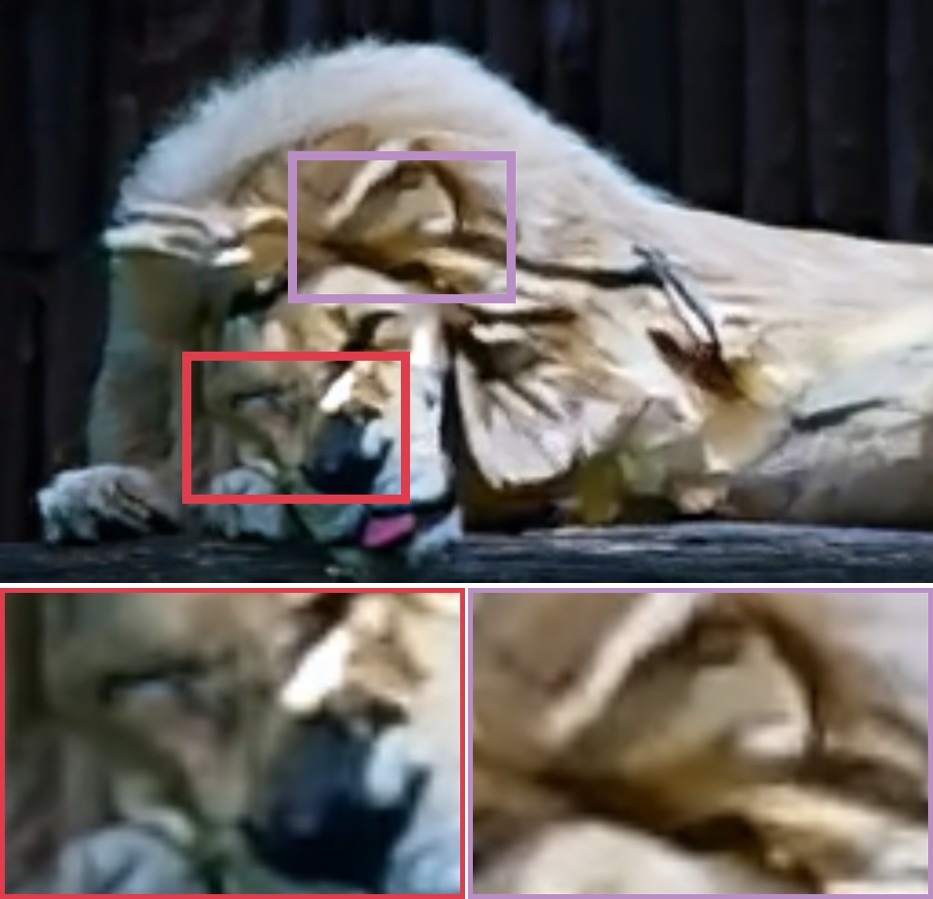}
        \caption{DA-CLIP~\cite{luo2025controlling}}
    \end{subfigure}\hfill
    \begin{subfigure}[t]{0.165\textwidth}
        \centering
        \includegraphics[width=\linewidth]{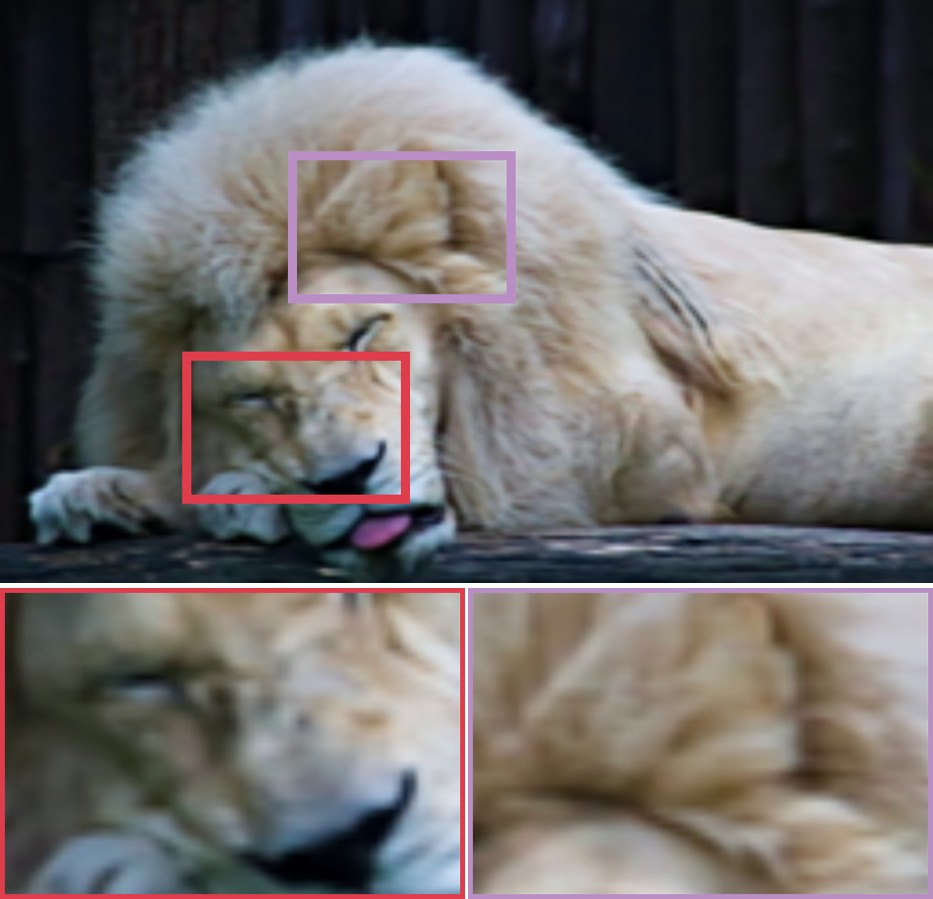}
        \caption{InstructIR~\cite{conde2024high}}
    \end{subfigure}\hfill
    \begin{subfigure}[t]{0.165\textwidth}
        \centering
        \includegraphics[width=\linewidth]{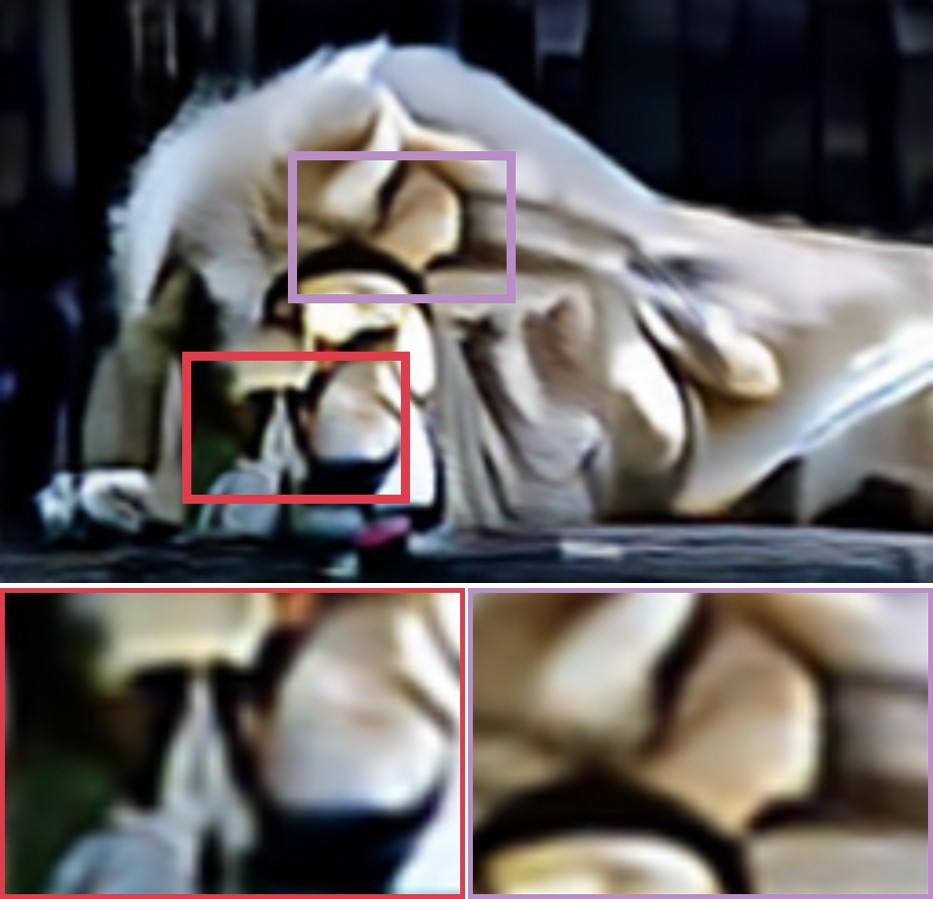}
        \caption{AutoDIR~\cite{jiang2024autodir}}
    \end{subfigure}\hfill
    \begin{subfigure}[t]{0.165\textwidth}
        \centering
        \includegraphics[width=\linewidth]{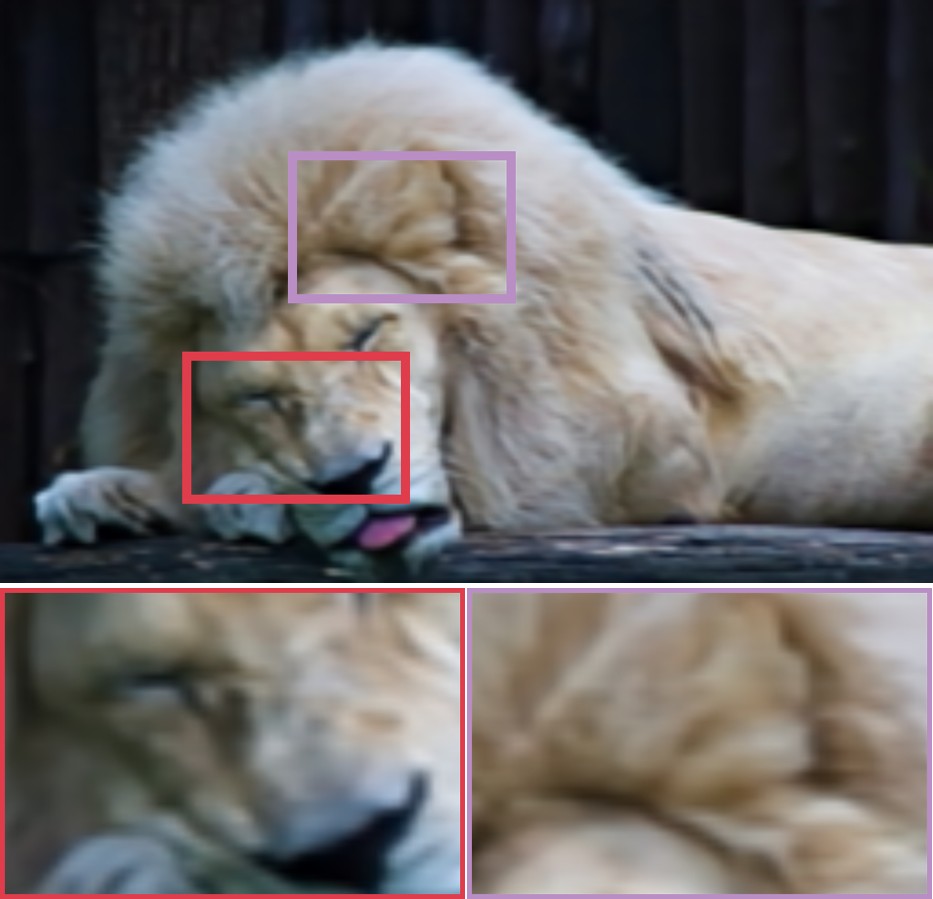}
        \caption{FoundIR~\cite{li2025foundir}}
    \end{subfigure}\hfill
    \begin{subfigure}[t]{0.165\textwidth}
        \centering
        \includegraphics[width=\linewidth]{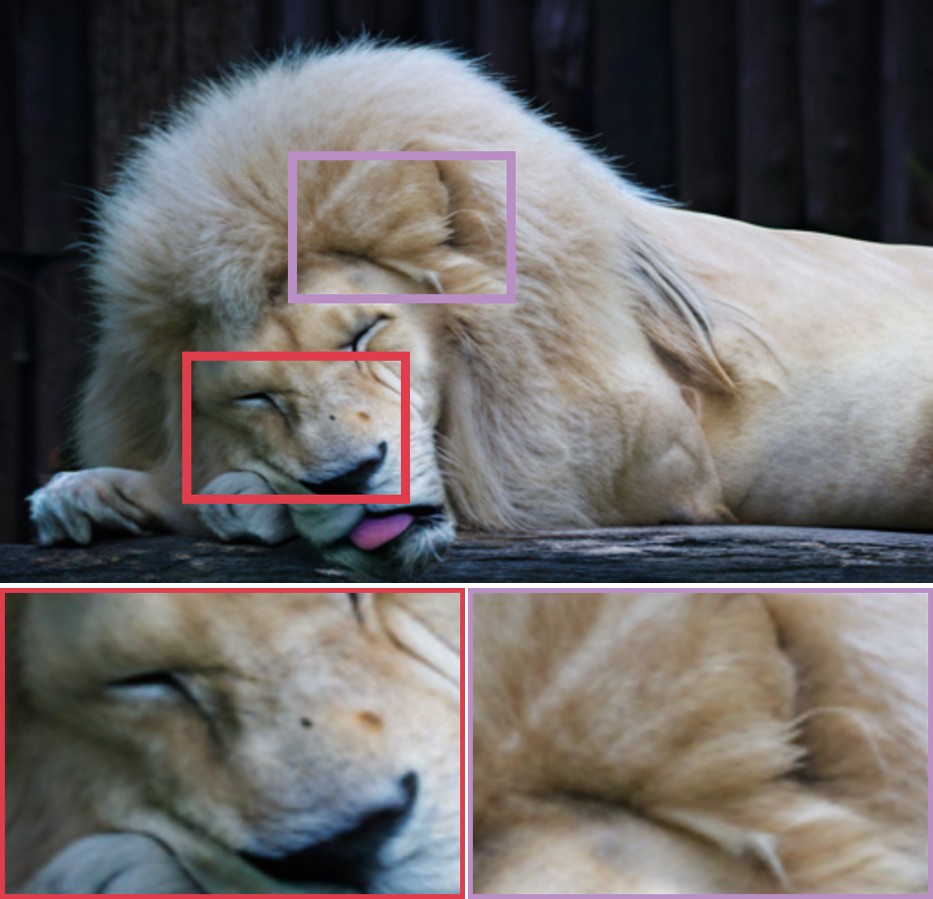}
        \caption{FoundIRv2~\cite{chen2026foundir}}
    \end{subfigure}\hfill

    % ================= Second Row =================
    
    \begin{subfigure}[t]{0.165\textwidth}
        \centering
        \includegraphics[width=\linewidth]{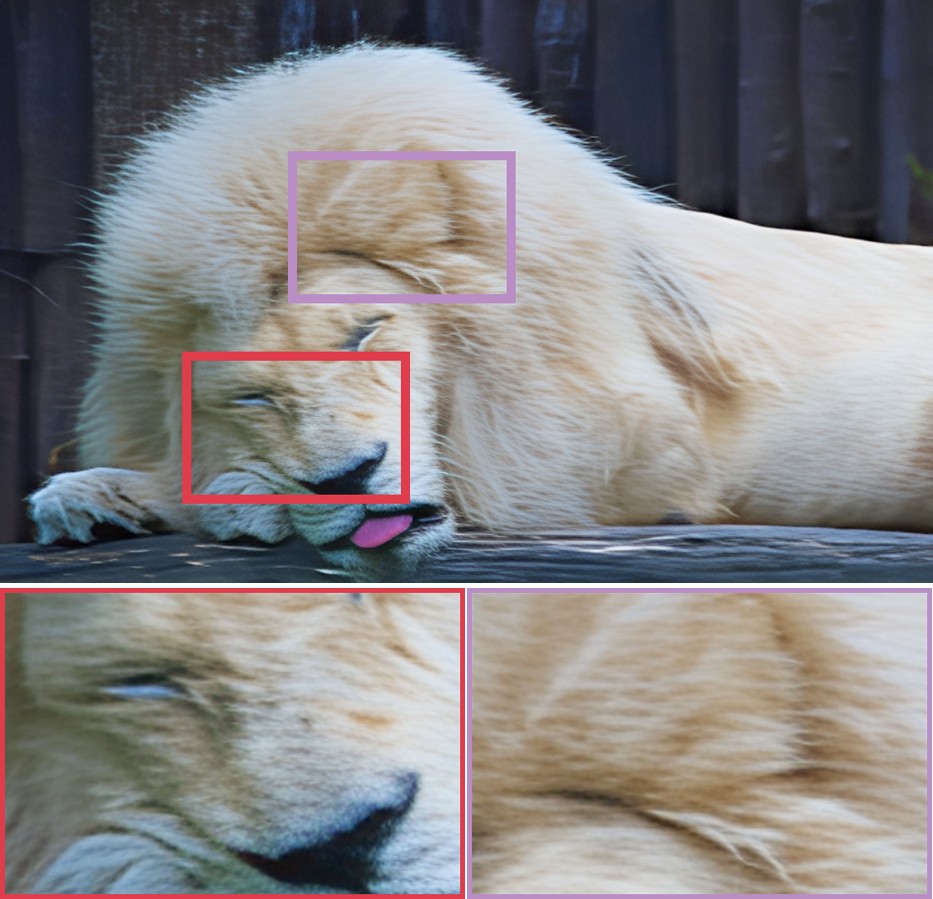}
        \caption{AgenticIR~\cite{AgenticIR}}
    \end{subfigure}\hfill
    \begin{subfigure}[t]{0.165\textwidth}
        \centering
        \includegraphics[width=\linewidth]{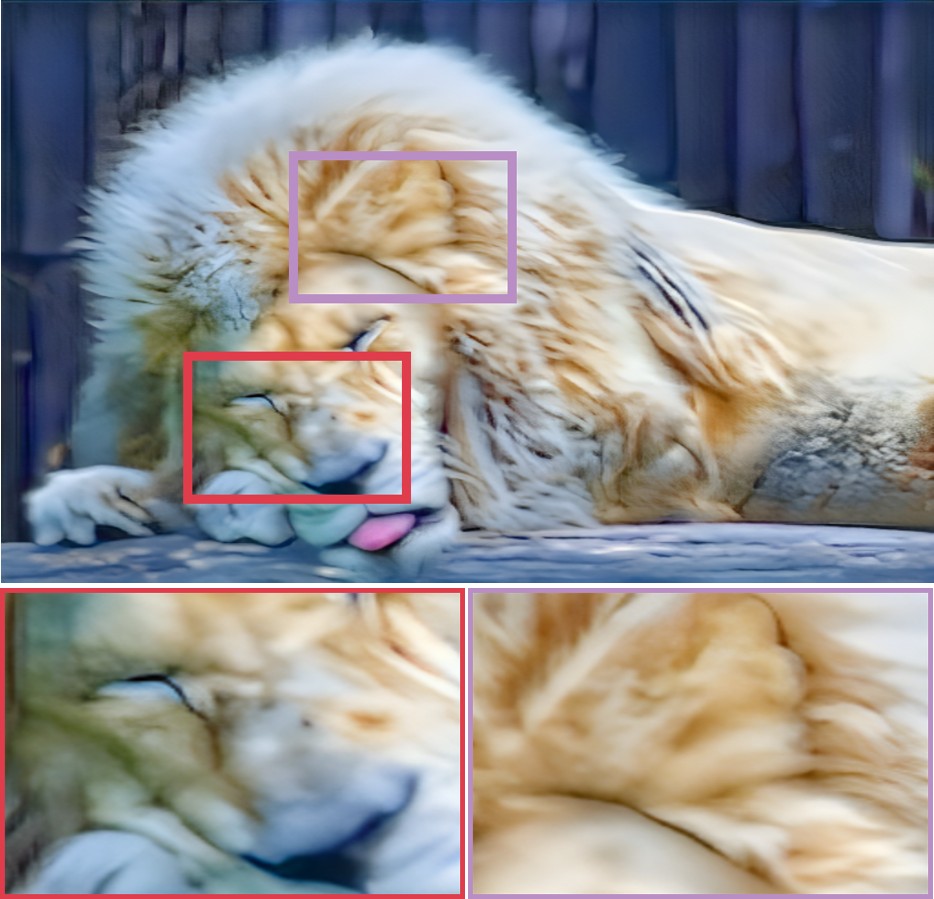}
        \caption{JarvisIR~\cite{Jarvisir}}
    \end{subfigure}\hfill
    \begin{subfigure}[t]{0.165\textwidth}
        \centering
        \includegraphics[width=\linewidth]{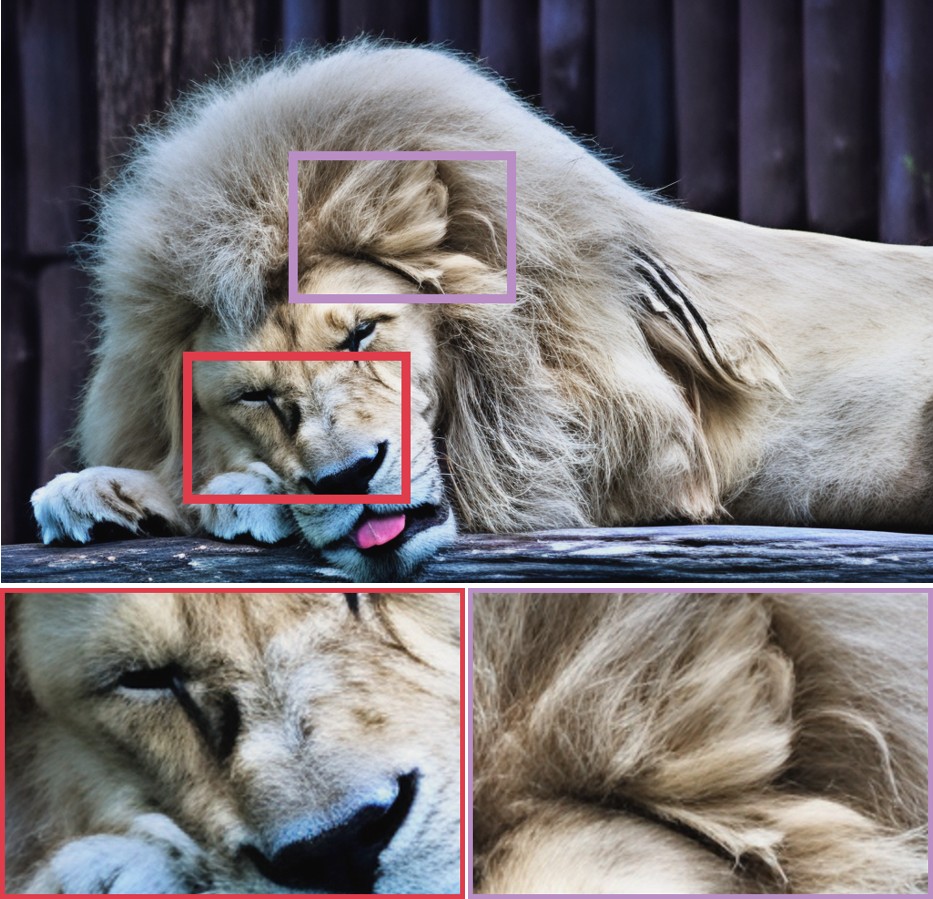}
        \caption{4KAgent~\cite{4KAgent}}
    \end{subfigure}\hfill
    \begin{subfigure}[t]{0.165\textwidth}
        \centering
        \includegraphics[width=\linewidth]{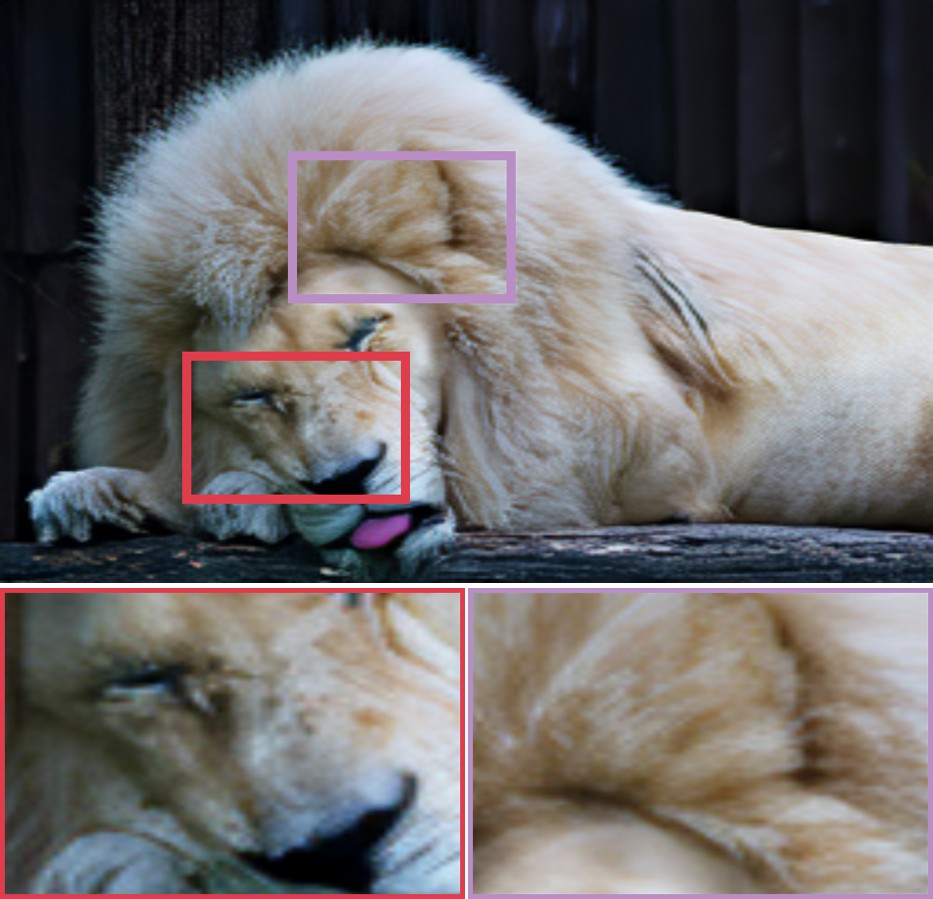}
        \caption{RAR~\cite{RAR}}
    \end{subfigure}\hfill
    \begin{subfigure}[t]{0.165\textwidth}
        \centering
        \includegraphics[width=\linewidth]{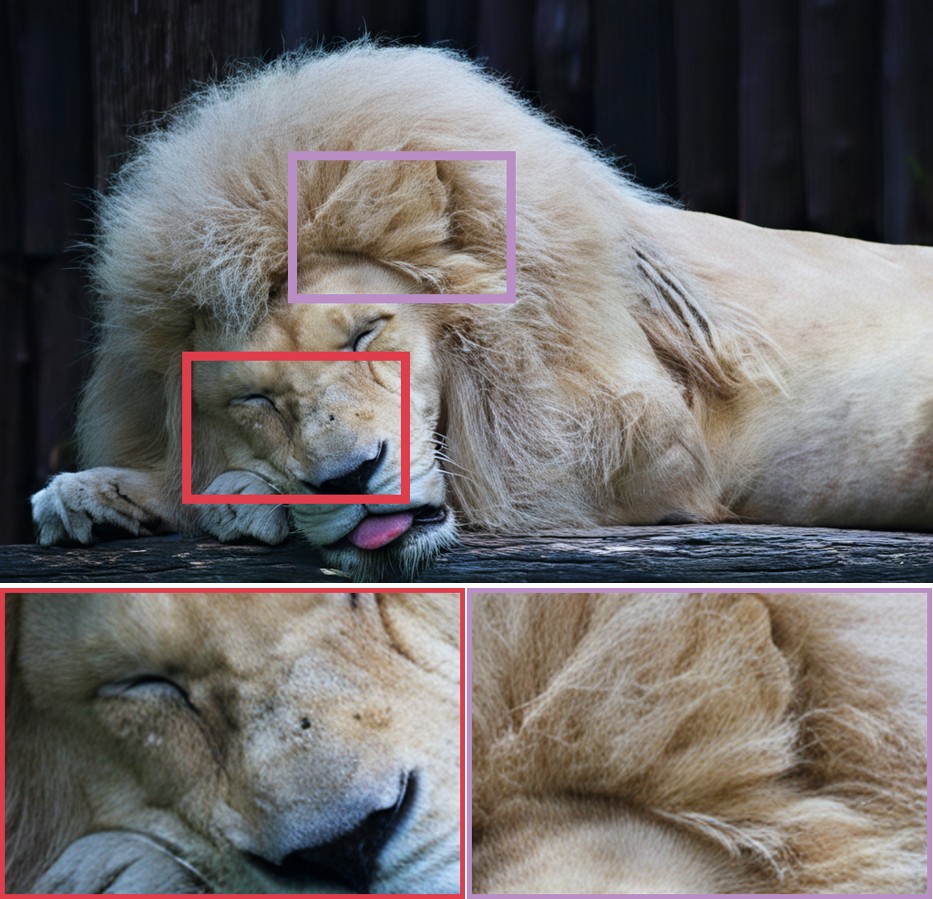}
        \caption{\textbf{GoLoIR (Ours)}}
    \end{subfigure}\hfill
    \begin{subfigure}[t]{0.165\textwidth}
        \centering
        \includegraphics[width=\linewidth]{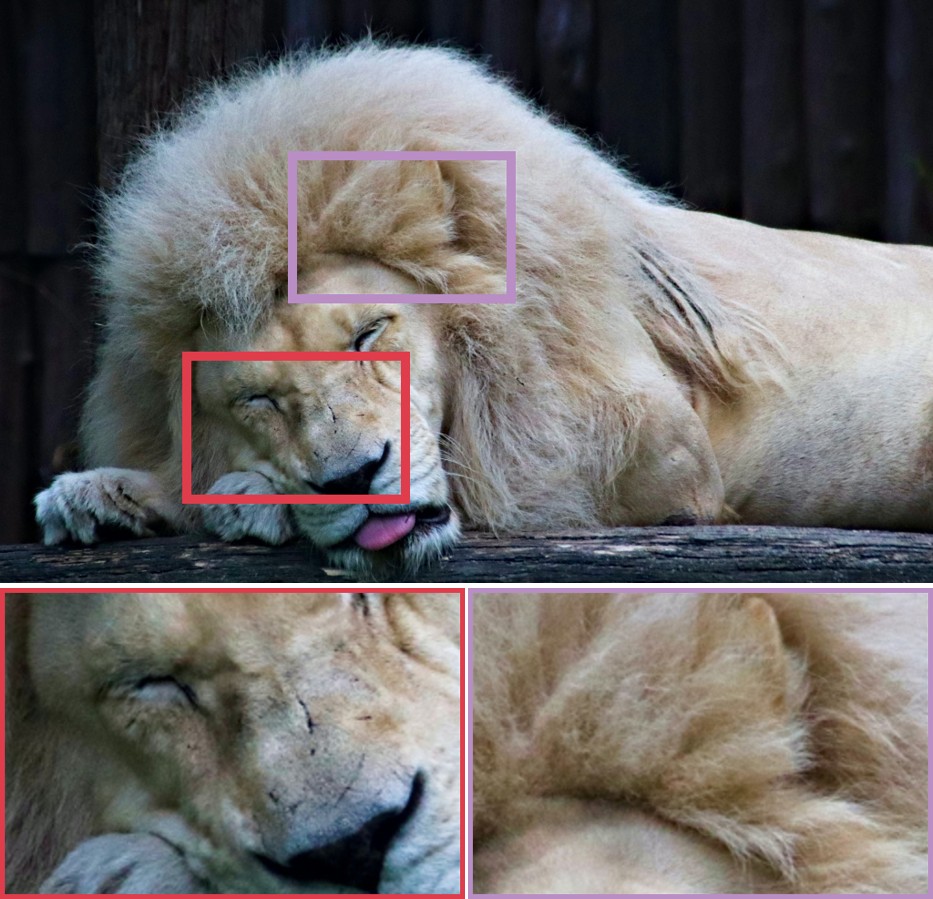}
        \caption{GT}
    \end{subfigure}\hfill
    \vspace{-2mm}
    \caption{Qualitative comparison on the MiO100~\cite{AgenticIR} dataset with multiple concurrent image degradations. Zoom in for a better view.}
    \label{fig:mio100}
    \vspace{-4mm}
\end{figure*}
%-------------------------------------------------------------------------

\subsection{Closed-loop skill evolution}

{\flushleft\textbf{Trajectory collection}.}
To support closed-loop skill evolution, GoLoIR records restoration trajectories $\xi_e=(m_e,\mathbf s_e,\mathcal S_e,\pi_e,\mathbf a_e,\Delta Q_e)$ when evolution is enabled, where $e$ indexes restoration trials and the components denote the restoration stage, degradation state, activated skills, plan, tool sequence, and quality gain, respectively.
The quality gain is defined as $\Delta Q_e=Q(Y_e)-Q(X_e)$, where $X_e$ and $Y_e$ denote the input and output of the evaluated restoration stage.
Each trajectory links skill-guided decisions to restoration outcomes, providing evidence for subsequent comparisons.
Successful and failed candidates are retained to capture effective strategies and failure patterns.
Global feedback evaluates whole-image results against the degraded input, while local feedback evaluates fused results against the global restoration result.
This separation avoids attributing local refinement gains to global execution.

\vspace{-5pt}
{\flushleft\textbf{Evidence accumulation}.}
Instead of updating from individual trials, GoLoIR compares different tool paths on the same input under matched degradation types and restoration stages.
When attributing a gain to a particular tool, other tool choices, execution order, and fusion settings are held fixed.
For two paths, let $\delta_e=Q(Y_e^{a})-Q(Y_e^{b})$ denote their difference in stage-final quality, where $Y_e^{a}$ and $Y_e^{b}$ are the respective outputs of the compared paths.
For a matched path pair, $\mathcal W_R^{(n)}$ contains up to the latest $R$ comparisons at evolution check $n$.
Let $u^{(n)}\in\{0,1\}$ denote the evolution decision, which is triggered only when all $R$ comparisons consistently favor the same path:
\vspace{-2pt}
\begin{equation}
\label{eq:evolution_trigger}
u^{(n)}=\eta\,\mathbb{I}\biggl[
\sum_{\delta\in\mathcal W_R^{(n)}}
\operatorname{sgn}(\delta)\in\{-R,R\}
\biggr],
\end{equation}
where $\mathbb{I}[\cdot]$ and $\operatorname{sgn}(\cdot)$ denote the indicator and sign functions, respectively.
Mixed preferences or insufficient comparisons do not trigger an update, but their evidence is retained.
Triggering evidence is marked as processed to prevent repeated updates.
The comparison count $R$ is specified in the implementation details and studied in the ablation.

\vspace{-5pt}
{\flushleft\textbf{Skill graph evolution}.}
A triggered update adjusts the affected skill's stage-specific tool priorities, applicability conditions, and historical competency according to the direction of the consistent comparisons.
Previously supported guidance is otherwise preserved.
Graph relations are revised only with evidence specific to their semantics: joint-versus-individual strategy comparisons can support \texttt{composes\_with} or \texttt{conflicts\_with}, whereas dependency and specialization require appropriate ordering or condition-specific comparisons.
Unsupported edges remain unchanged.
A trigger may update skill guidance alone when relational evidence is insufficient.
The graph evolves as:
%
% \vspace{-3pt}
\begin{equation}
\label{eq:skill_graph_evolution}
\mathcal G^{(n+1)}=\begin{cases}
\operatorname{Update}(\mathcal G^{(n)},\mathcal W_R^{(n)}), & u^{(n)}=1,\\
\mathcal G^{(n)}, & u^{(n)}=0,
\end{cases}
\end{equation}
% \vspace{-4pt}
%
where $\mathcal G^{(n)}$ denotes the skill graph at evolution check $n$, and $\operatorname{Update}(\cdot)$ modifies skills and supported graph relations based on accumulated evidence.
The evolved graph guides subsequent routing and planning.
With $\eta=1$, accepted updates persist across episodes for future skill routing.
With $\eta=0$, GoLoIR reuses the fixed skill graph without the computational cost of candidate-path exploration.

%-------------------------------------------------------------------------
\begin{table*}[t]
\renewcommand\arraystretch{1.2}
\caption{Comparison of quantitative results on the FoundIR dataset~\cite{li2025foundir}. \textbf{Bold} and \underline{underline} indicate the best and second-best results.}
\vspace{-2mm}
\resizebox{\linewidth}{!}{
\begin{tabular}{cl|ccccc|ccccc|ccccc}
\toprule
\multicolumn{2}{c|}{\multirow{2}{*}{Methods}}                   & \multicolumn{5}{c|}{\textbf{Blur+JPEG}}          & \multicolumn{5}{c|}{\textbf{Low-light+Rain}}           & \multicolumn{5}{c}{\textbf{Blur+Noise}}      \\
\multicolumn{2}{c|}{}                                           & MUSIQ$\uparrow$ & PaQ-2-PiQ$\uparrow$ & BRISQUE$\downarrow$ & LIQE$\uparrow$ & NIQE$\downarrow$ & MUSIQ$\uparrow$ & PaQ-2-PiQ$\uparrow$ & BRISQUE$\downarrow$ & LIQE$\uparrow$ & NIQE$\downarrow$ & MUSIQ$\uparrow$ & PaQ-2-PiQ$\uparrow$ & BRISQUE$\downarrow$ & LIQE$\uparrow$ & NIQE$\downarrow$ \\ \hline
\multicolumn{1}{c|}{\multirow{8}{*}{\rotatebox{90}{All-in-One Models}}} & TransWeather~\cite{valanarasu2022transweather} & 21.9865         & 41.3976             & 56.8638             & 1.0018         & 6.4513           & 36.1957         & 61.8224             & 40.6539             & 1.1999         & 7.4117           & 21.9130         & 37.6270             & 52.0244             & 1.0053         & 7.1407          \\
\multicolumn{1}{c|}{}                            & PromptIR~\cite{potlapalli2023promptir}     & 26.8351         & 40.3828             & 60.0489             & 1.0082         & 7.6719           & 49.3588         & 67.8367             & 40.9754             & 1.5899         & 6.7877           & 24.3409         & 34.3699             & 49.9728             & 1.0114         & 7.4873          \\
\multicolumn{1}{c|}{}                            & DiffUIR~\cite{zheng2024selective}      & 48.2400         & 66.9606             & 55.2295             & 1.4908         & 5.7372           & 47.9813         & 67.9613             & 52.0030             & 2.0410         & 6.6644           & 51.3447         & 65.3477             & 46.2111             & 1.9783         & 5.4129          \\
\multicolumn{1}{c|}{}                            & DA-CLIP~\cite{luo2025controlling}      & 24.3895         & 47.4072             & 55.3080             & 1.0039         & 6.6013           & 51.2756         & 68.1448             & 37.0048             & 1.6278         & 6.9363           & 30.6790         & 50.5289             & 51.2341             & 1.0195         & 6.6178          \\
\multicolumn{1}{c|}{}                            & InstructIR~\cite{conde2024high}   & 45.0994         & 66.1262             & 53.2772             & 1.3469         & 5.7423           & 52.7915         & 69.7217             & 28.2305             & 1.9973         & 5.5775           & 36.2122         & 54.4510             & 42.9529             & 1.1701         & 5.6638          \\
\multicolumn{1}{c|}{}                            & AutoDIR~\cite{jiang2024autodir}      & 33.8442         & 54.9549             & 56.8772             & 1.0169         & 6.8869           & 48.2812         & 68.3390             & 27.1422             & 1.5849         & 5.5794           & 29.7708         & 48.4074             & 49.5561             & 1.0208         & 6.6358          \\
\multicolumn{1}{c|}{}                            & FoundIR~\cite{li2025foundir}      & 49.6180         & 67.2285             & 58.5056             & 1.6153         & 6.1465           & 46.0444         & 67.3613             & 69.2203             & 2.1096         & 7.8501           & 41.5410         & 56.4258             & 48.0200             & 1.5838         & 5.9650          \\
\multicolumn{1}{c|}{}                            & FoundIRv2~\cite{chen2026foundir}    & \underline{58.9263}         & 71.4171             & 34.6394             & 2.5786         & \underline{4.7829}           & 52.3939         & 69.2301             & 22.4345             & 1.9436         & 5.9774           & 60.3924         & 70.0909             & 33.1891             & 2.8752         & \underline{4.5838}          \\ \hline
\multicolumn{1}{c|}{\multirow{4}{*}{\rotatebox{90}{Agents}}}      & AgenticIR~\cite{AgenticIR}    & 49.5099         & 68.1030             & 51.8822             & 1.6748         & 5.2517           & 52.1280         & 69.1733             & 34.0967             & 1.8987         & 5.9686           & 51.5199         & 66.7535             & 40.1135             & 2.1797         & 5.1231          \\
\multicolumn{1}{c|}{}                            & 4KAgent~\cite{4KAgent}      & 50.4556         & 68.3366             & 49.4273             & 1.8652         & 5.0149           & 54.3817         & \underline{71.3925}             & 28.0909             & 1.9138         & \underline{4.6275}           & 51.5844         & 65.9233             & 30.7555             & 2.2694         & 4.5968          \\
\multicolumn{1}{c|}{}                            & RAR~\cite{RAR}          & 56.6279         & \textbf{73.5529}             & \underline{28.3221}             & \textbf{4.7191}         & 6.1788           & \underline{55.6927}         & 71.2984             & \underline{18.4765}             & \textbf{3.5027}         & 8.0726           & \underline{61.9604}         & \textbf{74.5031}             & \underline{21.2840}             & \textbf{4.9060}         & 5.2580          \\ \rowcolor{gray!20}
\multicolumn{1}{c|}{}                            & GoLoIR (Ours)         & \textbf{68.9936}         & \underline{73.3746}             & \textbf{26.1035}             & \underline{4.0615}         & \textbf{3.5749}           & \textbf{57.7118}         & \textbf{71.8197}             & \textbf{12.2364}             & \underline{2.6209}         & \textbf{4.0749}           & \textbf{67.6501}         & \underline{73.1065}             & \textbf{20.9718}             & \underline{4.3636}         & \textbf{3.3290}          \\ \hline
\multicolumn{2}{c|}{\multirow{2}{*}{Methods}}                   & \multicolumn{5}{c|}{\textbf{Low-light+Blur+Noise}} & \multicolumn{5}{c|}{\textbf{Blur+Noise+JPEG}} & \multicolumn{5}{c}{\textbf{Low-light+Noise+JPEG}}    \\
\multicolumn{2}{c|}{}                                           & MUSIQ$\uparrow$ & PaQ-2-PiQ$\uparrow$ & BRISQUE$\downarrow$ & LIQE$\uparrow$ & NIQE$\downarrow$ & MUSIQ$\uparrow$ & PaQ-2-PiQ$\uparrow$ & BRISQUE$\downarrow$ & LIQE$\uparrow$ & NIQE$\downarrow$ & MUSIQ$\uparrow$ & PaQ-2-PiQ$\uparrow$ & BRISQUE$\downarrow$ & LIQE$\uparrow$ & NIQE$\downarrow$ \\ \hline
\multicolumn{1}{c|}{\multirow{8}{*}{\rotatebox{90}{All-in-One Models}}} & TransWeather~\cite{valanarasu2022transweather} & 25.4289         & 46.4889             & 53.3615             & 1.0041         & 6.9783           & 26.0449         & 48.2635             & 57.5993             & 1.0015         & 6.1252           & 31.8112         & 59.4914             & 52.7087             & 1.0048         & 5.6338          \\
\multicolumn{1}{c|}{}                            & PromptIR~\cite{potlapalli2023promptir}     & 23.6509         & 40.4088             & 51.3579             & 1.0083         & 7.3767           & 29.0011         & 45.9245             & 58.1902             & 1.0067         & 7.1358           & 45.6852         & 66.5264             & 51.7608             & 1.4878         & 5.5415          \\
\multicolumn{1}{c|}{}                            & DiffUIR~\cite{zheng2024selective}      & 45.2499         & 61.5841             & 43.9369             & 1.4142         & 5.4588           & 45.0407         & 59.6969             & 51.2463             & 1.3172         & 5.4158           & 60.9644         & 70.1403             & 48.1427             & 2.9422         & 4.6789          \\
\multicolumn{1}{c|}{}                            & DA-CLIP~\cite{luo2025controlling}      & 31.0831         & 44.3469             & 56.7994             & 1.0197         & 7.9288           & 26.7493         & 48.6159             & 57.4718             & 1.0030         & 6.6460           & 39.2025         & 63.3054             & 53.8562             & 1.0843         & 6.0307          \\
\multicolumn{1}{c|}{}                            & InstructIR~\cite{conde2024high}   & 30.6352         & 48.1758             & 37.4471             & 1.0499         & 6.0793           & 30.2333         & 47.7001             & 56.9953             & 1.0221         & 6.5787           & 60.0054         & 70.4414             & 38.8567             & 3.0557         & 3.8458          \\
\multicolumn{1}{c|}{}                            & AutoDIR~\cite{jiang2024autodir}      & 32.7051         & 50.1855             & 57.1628             & 1.0192         & 7.0172           & 30.0543         & 47.2421             & 49.7772             & 1.0156         & 5.5908           & 46.5773         & 63.8357             & 47.9185             & 1.4190         & 5.3848          \\
\multicolumn{1}{c|}{}                            & FoundIR~\cite{li2025foundir}      & 44.6986         & 62.4718             & 45.3466             & 1.7593         & 5.6327           & 52.6187         & 67.9495             & 52.2371             & 1.9060         & 5.8650           & 60.3038         & 70.0701             & 47.2394             & 3.0275         & 4.7557          \\
\multicolumn{1}{c|}{}                            & FoundIRv2~\cite{chen2026foundir}    & \underline{52.2047}         & 66.0151             & 28.8385             & 2.0382         & 5.3494           & 50.5506         & 66.5987             & 36.2739             & 2.1050         & 5.4092           & \underline{62.0668}         & 70.2908             & 33.1903             & 3.4371         & 4.3075          \\ \hline 
\multicolumn{1}{c|}{\multirow{4}{*}{\rotatebox{90}{Agents}}}      & AgenticIR~\cite{AgenticIR}    & 47.8701         & 62.6841             & 34.4353             & 1.8153         & 5.3696           & 53.5557         & 68.2661             & 43.5288             & 1.9394         & 4.6136           & 54.3467         & 68.2126             & 37.4420             & 2.7188         & 3.7812          \\
\multicolumn{1}{c|}{}                            & 4KAgent~\cite{4KAgent}      & 51.8379         & 68.1885             & 33.9563             & 2.1830         & \underline{4.7193}           & 54.5781         & 69.0414             & 42.8928             & 2.0999         & \underline{4.5512}           & 58.1203         & 69.0583             & 34.5397             & 3.1929         & \underline{3.5460}          \\
\multicolumn{1}{c|}{}                            & RAR~\cite{RAR}          & 50.0555         & \underline{68.7359}             & \textbf{22.6211}             & \underline{3.5610}         & 4.7599           & \underline{57.8598}         & \textbf{75.0095}             & \textbf{17.3115}             & \textbf{4.6064}         & 4.6786           & 49.9931         & \underline{70.4907}             & \underline{29.6412}             & \underline{3.6879}         & 5.2780          \\ \rowcolor{gray!20}
\multicolumn{1}{c|}{}                            & GoLoIR (Ours)         & \textbf{68.0452}         & \textbf{72.4486}             & \underline{25.0163}             & \textbf{3.6761}         & \textbf{3.6087}           & \textbf{68.0921}         & \underline{72.8375}             & \underline{31.3815}             & \underline{3.9169}         & \textbf{4.0273}           & \textbf{66.7788}         & \textbf{71.5942}             & \textbf{27.8854}             & \textbf{4.0715}         & \textbf{3.3658}          \\ \bottomrule
\end{tabular}
}
\vspace{-3mm}
\label{Tab:FoundIR}
\end{table*}

\begin{figure*}[t]
	\footnotesize
	\begin{center}
		\begin{tabular}{c c c c c c c c}
			 \multicolumn{3}{c}{\multirow{5}*[48pt]{
            \hspace{-2.5mm} \includegraphics[width=0.42\linewidth,height=0.245\linewidth]{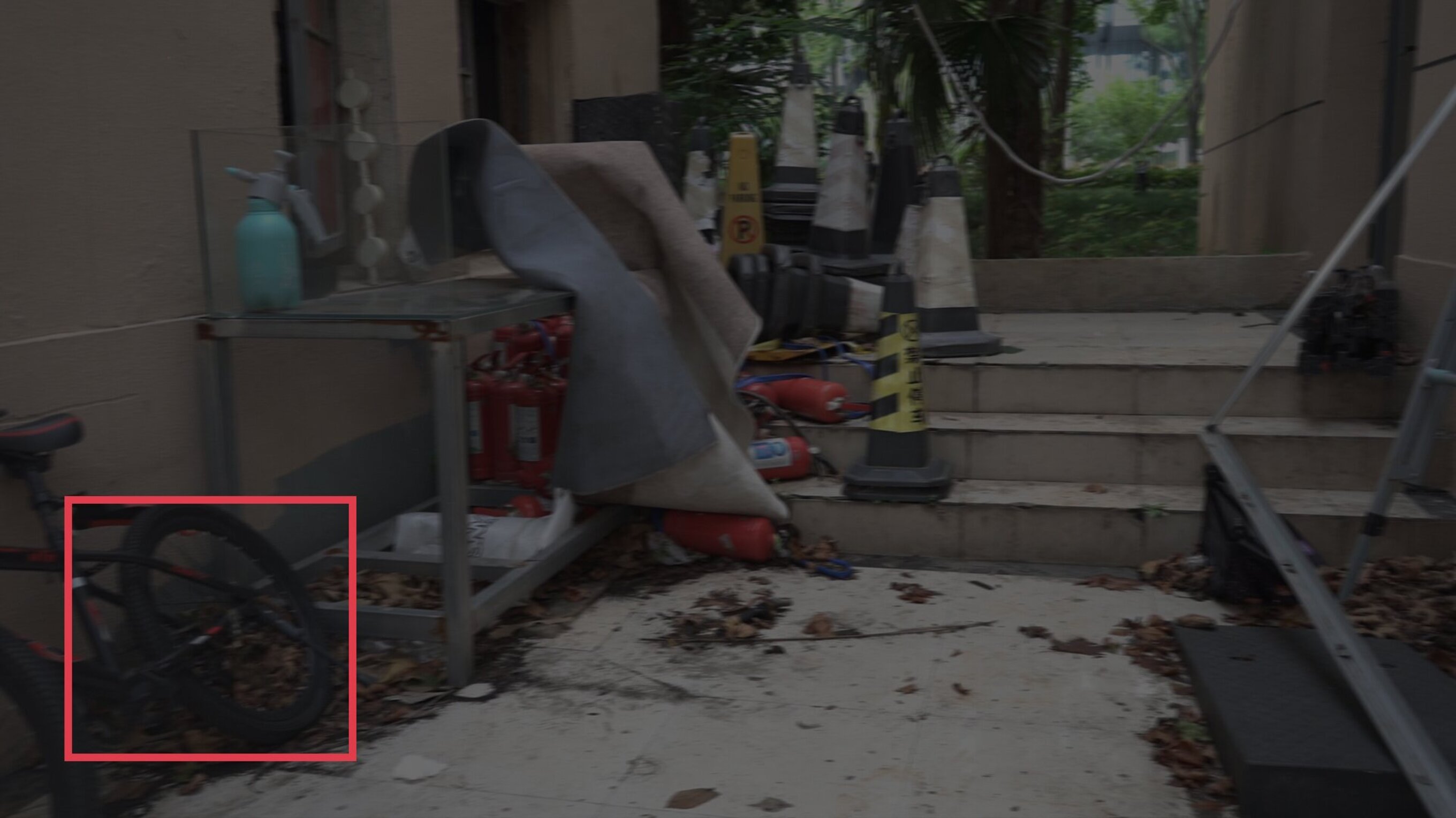}}}
            & \hspace{-4.0mm} \includegraphics[width=0.11\linewidth]{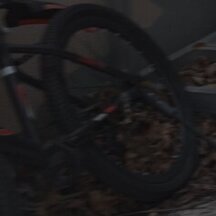}
            & \hspace{-4.0mm} \includegraphics[width=0.11\linewidth]{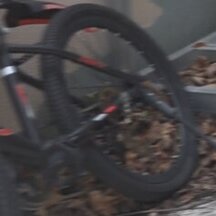} 
            & \hspace{-4.0mm} \includegraphics[width=0.11\linewidth]{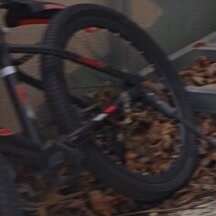} 
            & \hspace{-4.0mm} \includegraphics[width=0.11\linewidth]{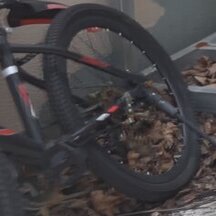} 
            & \hspace{-4.0mm} \includegraphics[width=0.11\linewidth]{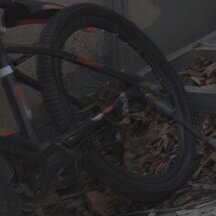} 
              \\
		\multicolumn{3}{c}{~}     
        & \hspace{-4.0mm} LQ patch 
        & \hspace{-4.0mm} PromptIR~\cite{potlapalli2023promptir}
        & \hspace{-4.0mm} InstructIR~\cite{conde2024high}
        & \hspace{-4.0mm} FoundIR~\cite{li2025foundir} 
        & \hspace{-4.0mm} FoundIR-v2~\cite{chen2026foundir} \\  	
	\multicolumn{3}{c}{~} 
        & \hspace{-4.0mm} \includegraphics[width=0.11\linewidth]{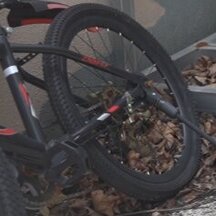}
        & \hspace{-4.0mm} \includegraphics[width=0.11\linewidth]{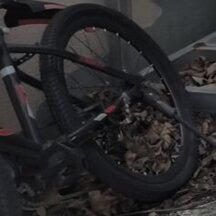} 
        & \hspace{-4.0mm} \includegraphics[width=0.11\linewidth]{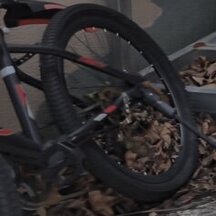} 
        & \hspace{-4.0mm} \includegraphics[width=0.11\linewidth]{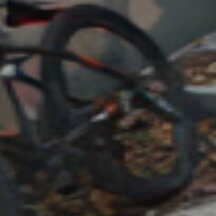} 
        & \hspace{-4.0mm} \includegraphics[width=0.11\linewidth]{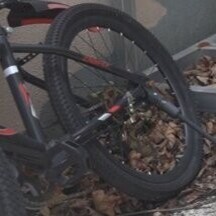} 
        \\
	\multicolumn{3}{c}{\hspace{-4.0mm} LQ (Low-light+Blur+Noise)} 
        & \hspace{-4.0mm} GT patch
        & \hspace{-4.0mm} AgenticIR~\cite{AgenticIR}
        & \hspace{-4.0mm} 4KAgent~\cite{4KAgent}
        & \hspace{-4.0mm} RAR~\cite{RAR}
        & \hspace{-4.0mm} \textbf{GoLoIR (Ours)} \\ 	
		\end{tabular}
	\end{center}
	\vspace{-6mm}
	\caption{Qualitative comparison on the FoundIR~\cite{li2025foundir} dataset with low-light, blur and noise degradations. Zoom in for a better view.}
	\label{fig:foundir}
	\vspace{-4mm}
\end{figure*}

\vspace{-2mm}
\section{Experiments}
\label{sec:experiments}

\vspace{-1mm}
\subsection{Experimental settings}
\vspace{-1mm}

{\flushleft\textbf{Implementation details}.}
We employ Qwen3-VL~\cite{qwen3vl} and LLaVA~\cite{llava} for scene understanding and object identification, DepictQA~\cite{depictqa} for global and local degradation assessment, and Grounding DINO~\cite{groundingdino} for object localization to support region-specific restoration.
Our restoration toolbox includes a collection of tools~\cite{chen2025faithdiff,chen2026foundir,lin2024diffbir,chen2023activating,liang2021swinir,tu2022maxim,zamir2021multi,zamir2022restormer,chen2024comparative,jiang2021towards,lee2021iterative,wu2023ridcp,song2022vision}
for handling eight degradation types: defocus blur, motion blur,
low resolution, low-light, noise, haze, rain, and JPEG compression artifacts.
All models and restoration tools use publicly available pretrained weights without fine-tuning.
Bounding boxes are expanded by 15\%, and soft fusion uses 16-pixel feathering followed by Gaussian smoothing.
Skill evolution requires $R=5$ consecutive consistent matched comparisons.
All experiments are conducted on four NVIDIA A800 80GB PCIe GPUs.
The code will be publicly released.

\vspace{-2mm}
{\flushleft\textbf{Evaluation benchmarks and metrics}.}
To evaluate our method, we employ recent coupled-degradation benchmarks, MiO100~\cite{AgenticIR} and FoundIR~\cite{li2025foundir}.
MiO100 comprises 16 degradation combinations across Groups A--C, with two concurrent degradations in Groups A and B and three in Group C, while FoundIR is evaluated on six real-world coupled degradation combinations.
Additionally, we collect a real-world dataset, named RealMixDeg, comprising 43 images with diverse combinations of real-world degradations.
To comprehensively evaluate restoration performance, we use full-reference metrics (\textit{i.e.}, PSNR, SSIM~\cite{Wang2004ImageQA}, and LPIPS~\cite{Zhang2018TheUE}) to assess restoration fidelity against ground truth, and no-reference metrics (\textit{i.e.}, MUSIQ~\cite{ke2021musiq}, NIQE~\cite{mittal2012making}, PaQ-2-PiQ~\cite{ying2020patches}, LIQE~\cite{zhang2023blind}, and BRISQUE~\cite{mittal2011blind}) to evaluate perceptual quality.

%------------------------------------------------------------------------
\begin{figure*}[t]
    \centering
    \captionsetup[subfigure]{}
    \begin{subfigure}[t]{0.161\textwidth}
        \centering
        \includegraphics[width=\linewidth]{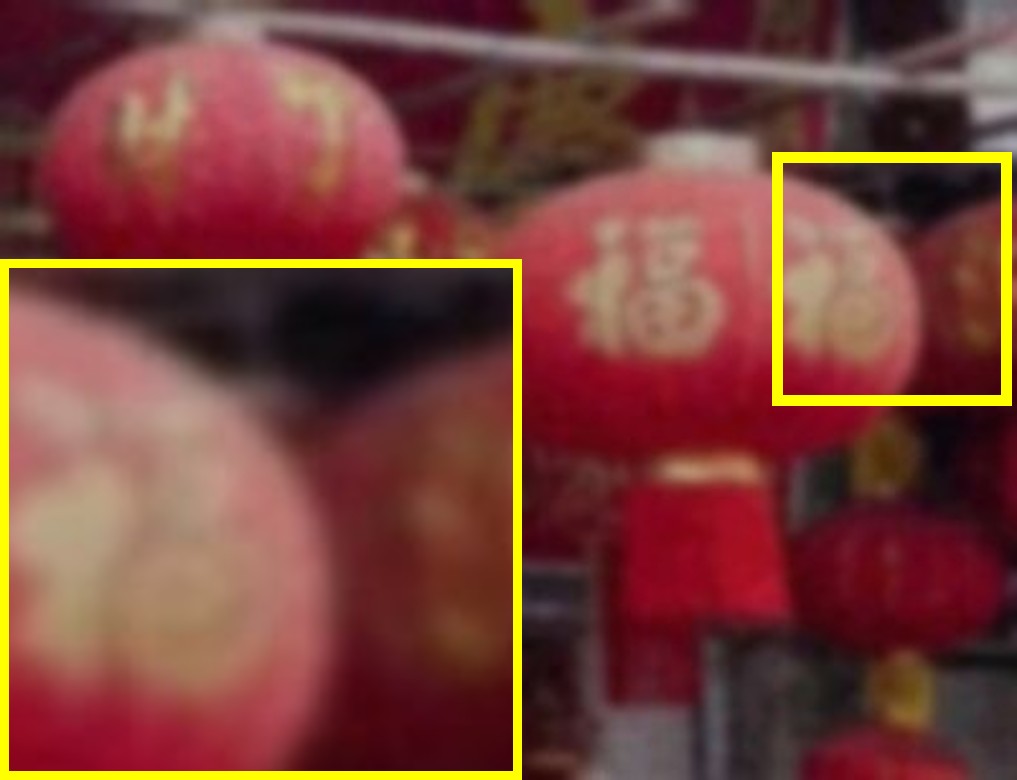}
        \caption{LQ patch}
    \end{subfigure}\hfill
    \begin{subfigure}[t]{0.161\textwidth}
        \centering
        \includegraphics[width=\linewidth]{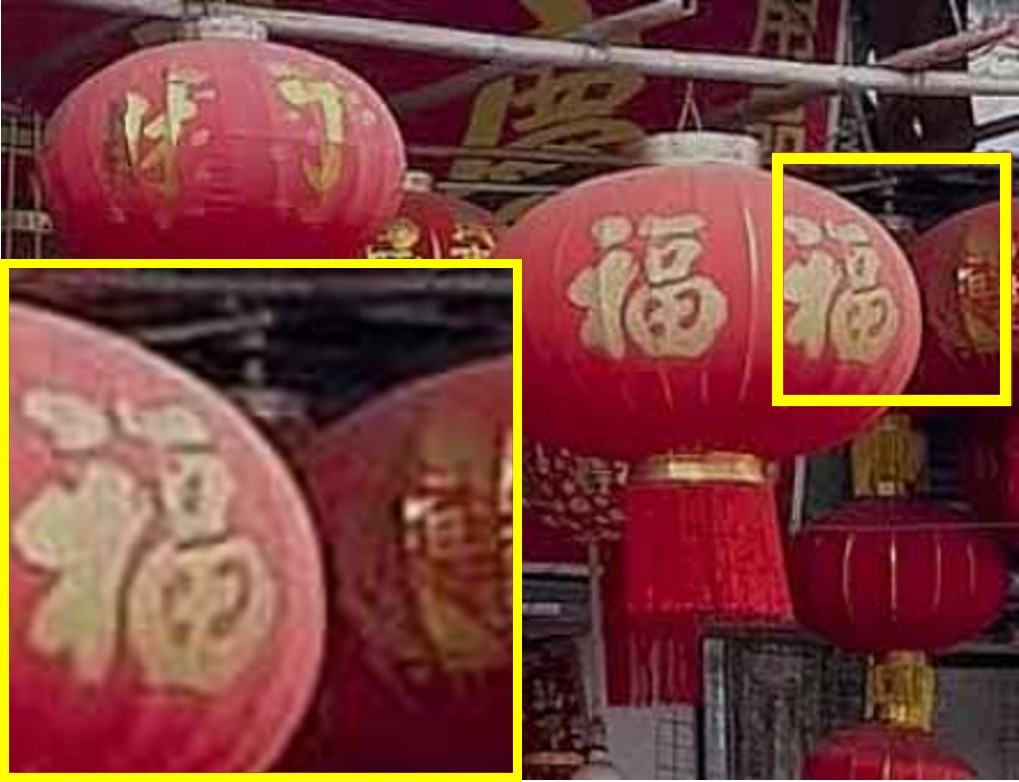}
        \caption{AgenticIR~\cite{AgenticIR}}
    \end{subfigure}\hfill
    \begin{subfigure}[t]{0.161\textwidth}
        \centering
        \includegraphics[width=\linewidth]{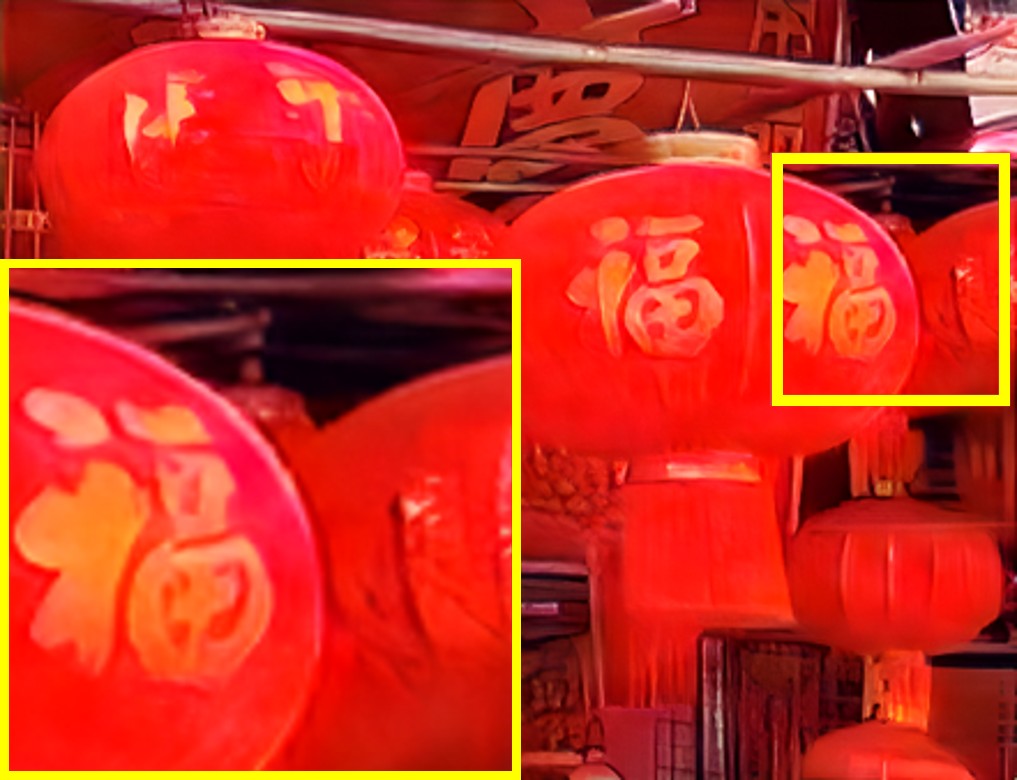}
        \caption{JarvisIR~\cite{Jarvisir}}
    \end{subfigure}\hfill
    \begin{subfigure}[t]{0.161\textwidth}
        \centering
        \includegraphics[width=\linewidth]{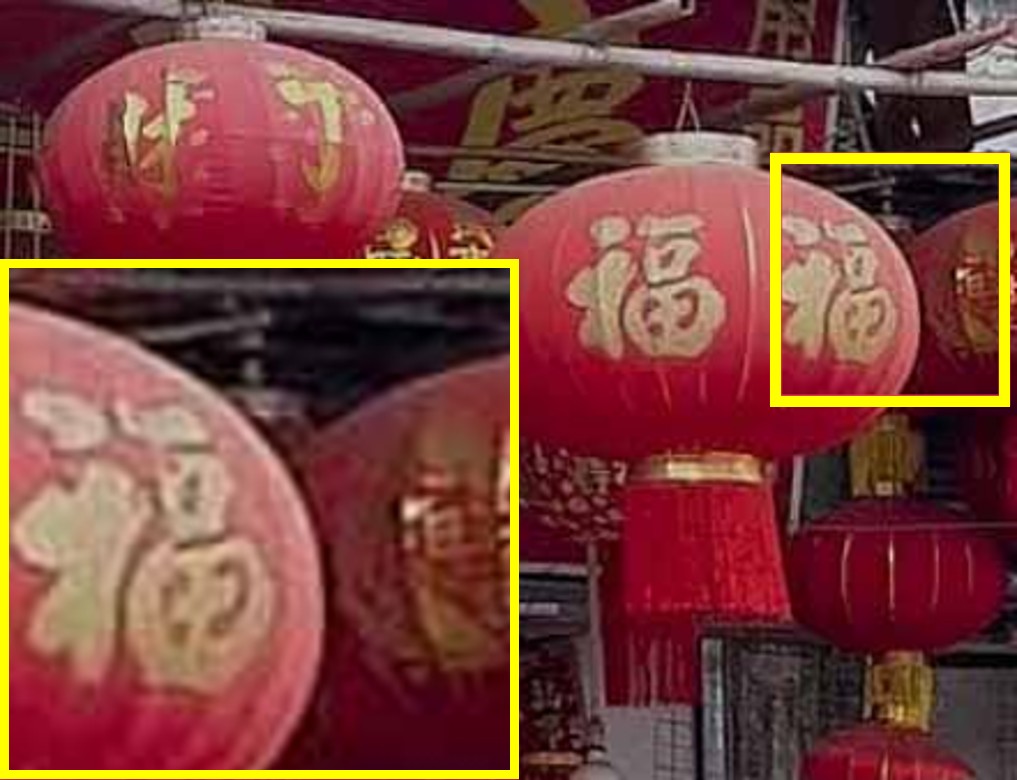}
        \caption{4KAgent~\cite{4KAgent}}
    \end{subfigure}\hfill
    \begin{subfigure}[t]{0.161\textwidth}
        \centering
        \includegraphics[width=\linewidth]{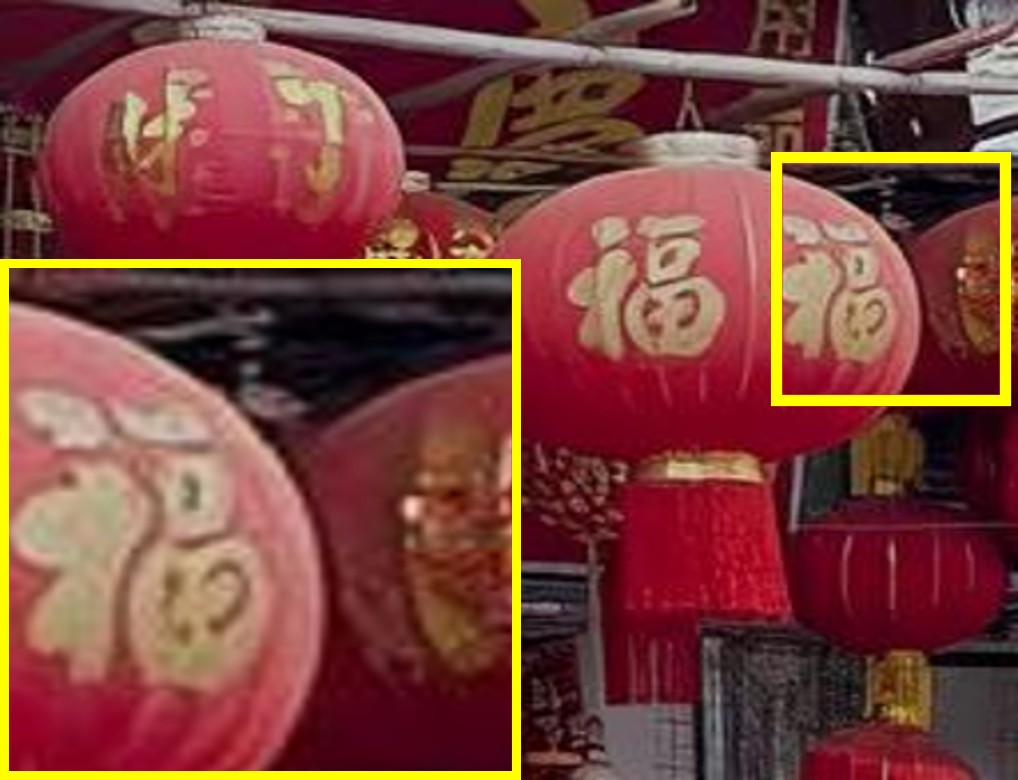}
        \caption{RAR~\cite{RAR}}
    \end{subfigure}\hfill
    \begin{subfigure}[t]{0.161\textwidth}
        \centering
        \includegraphics[width=\linewidth]{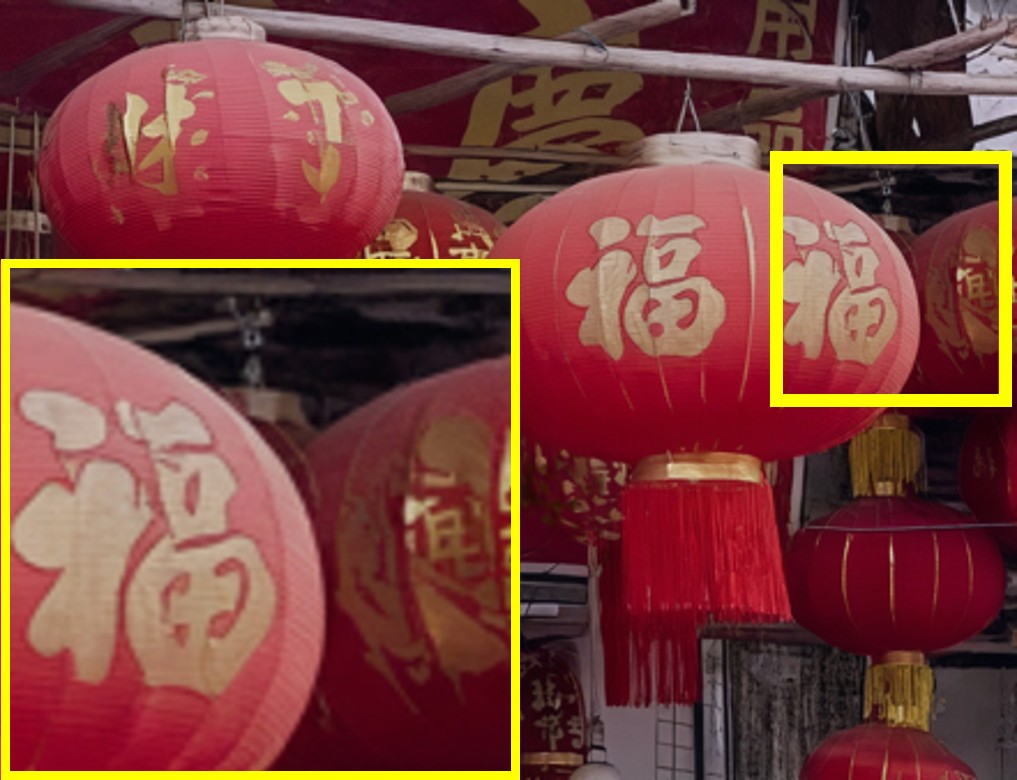}
        \caption{\textbf{GoLoIR (Ours)}}
    \end{subfigure}

    \vspace{-2mm}
    \caption{Qualitative comparison on the RealMixDeg dataset under complex real-world degradations. Zoom in for a better view.}
    \label{fig:realmixdeg}
    \vspace{-5mm}
\end{figure*}
%-------------------------------------------------------------------------

\subsection{Comparisons with the state of the art}
\label{sec:comparisons}

For a thorough evaluation, we compare our method with ten all-in-one methods (\textit{i.e.}, TransWeather~\cite{valanarasu2022transweather}, PromptIR~\cite{potlapalli2023promptir}, DiffUIR~\cite{zheng2024selective}, MiOIR~\cite{kong2024towards}, DA-CLIP~\cite{luo2025controlling}, InstructIR~\cite{conde2024high}, AutoDIR~\cite{jiang2024autodir}, AdaIR~\cite{cui2024adair}, FoundIR~\cite{li2025foundir}, and FoundIRv2~\cite{chen2026foundir}) and four agent-based methods (\textit{i.e.}, AgenticIR~\cite{AgenticIR}, JarvisIR~\cite{Jarvisir}, 4KAgent~\cite{4KAgent}, and RAR~\cite{RAR}).

\vspace{-2mm}
{\flushleft\textbf{Evaluation on the MiO100 dataset}.}
Table~\ref{Tab:MiO100} presents the quantitative comparisons on MiO100 across three groups with concurrent degradations.
GoLoIR achieves the best performance in LPIPS, MUSIQ, and NIQE across all groups, demonstrating consistent improvements in perceptual quality under compound degradations.
Notably, on the more challenging Group C with three concurrent degradations, our method reduces LPIPS by 15.8\% over the second-best method, while improving MUSIQ by 7.99 and reducing NIQE by 14.8\%.
Meanwhile, GoLoIR maintains competitive restoration fidelity, achieving the highest PSNR in Groups A and C and the second-highest in Group B.
Figure~\ref{fig:mio100} presents qualitative comparisons on MiO100 Group A with concurrent motion blur and low-light degradations.
While existing methods either leave residual degradations or introduce excessive enhancement, GoLoIR achieves more balanced illumination and clearer structures across the entire image.
Notably, our method recovers finer details around the dog's eyes and collar, where competing methods exhibit noticeable blur or detail loss.
These results highlight the effectiveness of the global-to-local restoration workflow in improving overall visual quality while preserving fine-grained local structures.

%-------------------------------------------------------------------------
\begin{table}[t]
\renewcommand\arraystretch{1.2}
\caption{Quantitative comparison on the RealMixDeg dataset.}
\vspace{-3mm}
\resizebox{\linewidth}{!}{
\begin{tabular}{cl|ccccc}
\toprule
\multicolumn{2}{c|}{Methods}
& MUSIQ$\uparrow$
& PaQ-2-PiQ$\uparrow$
& BRISQUE$\downarrow$
& LIQE$\uparrow$
& NIQE$\downarrow$ \\ \hline
\multicolumn{1}{c|}{\multirow{8}{*}{\rotatebox{90}{All-in-One}}}
& PromptIR~\cite{potlapalli2023promptir}
& 61.3555 & 74.2698 & 25.8072 & 3.9210 & 5.4500 \\
\multicolumn{1}{c|}{}
& MiOIR~\cite{kong2024towards}
& 63.7469 & 74.8267 & 27.7064 & 4.0945 & 5.5568 \\
\multicolumn{1}{c|}{}
& DA-CLIP~\cite{luo2025controlling}
& 65.0534 & 75.2121 & 24.8279 & 4.2400 & 5.4519 \\
\multicolumn{1}{c|}{}
& InstructIR~\cite{conde2024high}
& 64.7079 & 74.3387 & 29.7377 & 4.1633 & 5.7710 \\
\multicolumn{1}{c|}{}
& AutoDIR~\cite{jiang2024autodir}
& 60.0781 & 74.4592 & 24.2245 & 3.9404 & 5.7596 \\
\multicolumn{1}{c|}{}
& AdaIR~\cite{cui2024adair}
& 62.2022 & 74.2163 & 28.2749 & 3.9835 & 5.4914 \\
\multicolumn{1}{c|}{}
& FoundIR~\cite{li2025foundir}
& 62.2328 & 74.2111 & 29.0472 & 4.0336 & 5.3580 \\
\multicolumn{1}{c|}{}
& FoundIRv2~\cite{chen2026foundir}
& 66.8190 & 74.5319 & \underline{17.0706} & 3.8466 & \underline{4.3916} \\ \hline
\multicolumn{1}{c|}{\multirow{5}{*}{\rotatebox{90}{Agent}}}
& AgenticIR~\cite{AgenticIR}
& 68.1927 & 74.9709 & 23.4031 & 4.1603 & 5.1685 \\
\multicolumn{1}{c|}{}
& JarvisIR~\cite{Jarvisir}
& \underline{70.9693} & \textbf{76.6440} & 24.9620 & 4.2414 & 4.8573 \\
\multicolumn{1}{c|}{}
& 4KAgent~\cite{4KAgent}
& 68.4629 & 75.2023 & 23.3574 & 4.1783 & 4.7025 \\
\multicolumn{1}{c|}{}
& RAR~\cite{RAR}
& 63.3325 & 75.7811 & 17.9715 & \textbf{4.5576} & 5.3011 \\
\rowcolor{gray!20}
\multicolumn{1}{c|}{}
& GoLoIR (Ours)
& \textbf{71.0003}
& \underline{75.7949}
& \textbf{10.8437}
& \underline{4.2973}
& \textbf{3.5987} \\
\bottomrule
\end{tabular}
}
\vspace{-5mm}
\label{Tab:real}
\end{table}

\vspace{-3mm}

{\flushleft\textbf{Evaluation on the FoundIR dataset}.}
Table~\ref{Tab:FoundIR} compares restoration performance on six coupled degradation combinations, including three two-degradation and three three-degradation settings.
GoLoIR ranks first on 21 of 30 metrics and second on the remaining nine.
For three-degradation settings, it leads on 11 of 15 metrics, achieving the best MUSIQ and NIQE across all three combinations.
Notably, GoLoIR surpasses the second-best RAR by 10.23 MUSIQ points on Blur+Noise+JPEG.
Figure~\ref{fig:foundir} presents qualitative comparisons under low-light, blur, and noise degradations.
While existing methods leave residual degradations or introduce color distortions, GoLoIR restores balanced illumination and finer details around the yellow advertising sign and its heart-shaped pattern.
These findings highlight the value of coordinating global restoration and local refinement.

\vspace{-3mm}

{\flushleft\textbf{Evaluation on the RealMixDeg dataset}.}
\Cref{Tab:real} presents quantitative comparisons on RealMixDeg.
GoLoIR achieves a BRISQUE of 10.84, reducing it by 36.5\% over the second-best method, alongside favorable MUSIQ and NIQE scores.
These results indicate improved perceptual quality under diverse real-world degradations without paired ground truth.
Figure~\ref{fig:realmixdeg} presents enlarged patch comparisons under complex degradations.
While existing methods leave blurred character boundaries or introduce excessive color saturation, GoLoIR recovers clearer Chinese characters on the lantern, particularly fine strokes, while preserving natural colors.
These results demonstrate improved local detail preservation, color fidelity, and visual consistency under complex real-world degradations.

%-------------------------------------------------------------------------
\begin{table}[t]
\renewcommand\arraystretch{1.2}
\caption{Comparison of restoration tool types, inference time, and perceptual quality. Task, Diff., and AIO denote task-specific, diffusion-based, and all-in-one restoration tools, respectively.}
\vspace{-2mm}
\resizebox{\linewidth}{!}{
\begin{tabular}{l|ccc|cc}
\toprule
Methods
& Task
& Diff.
& AIO
& Inference Time (s)$\downarrow$
& MUSIQ$\uparrow$ \\ \hline
RestoreAgent~\cite{Restoreagent}
& $\checkmark$ & $\times$ & $\times$ & -- & -- \\
AgenticIR~\cite{AgenticIR}
& $\checkmark$ & $\checkmark$ & $\times$ & 94.4 & 45.5304 \\
4KAgent~\cite{4KAgent}
& $\checkmark$ & $\checkmark$ & $\times$ & 528.4 & 63.0385 \\
OPERA~\cite{zhu2026opera}
& $\checkmark$ & $\times$ & $\times$ & -- & -- \\
\rowcolor{gray!20}
GoLoIR (Ours)
& $\checkmark$ & $\checkmark$ & $\checkmark$ & 339.8 & 74.8414 \\
\bottomrule
\end{tabular}
}
\vspace{-5mm}
\label{Tab:ToolTypes}
\end{table}
%-------------------------------------------------------------------------

\vspace{-3mm}

{\flushleft\textbf{Runtime analysis}.}
For a fair comparison, we adopt the service-based setup of~\cite{4KAgent} for runtime evaluation.
\Cref{Tab:ToolTypes} compares runtime and perceptual quality across restoration agents.
GoLoIR achieves a runtime of 339.8 s, reducing inference time by 35.7\% compared with 4KAgent, while improving MUSIQ by 11.80 points.
Although AgenticIR requires less time, it achieves substantially lower perceptual quality.
The additional latency of GoLoIR mainly arises from region-specific degradation assessment and selective local refinement, which increase computational overhead during local processing.
Nevertheless, these operations help address residual degradations, enabling GoLoIR to balance restoration quality and computational efficiency.

\vspace{-2mm}
\subsection{Ablation analysis and discussion}
\label{sec:analysis}

\vspace{-1mm}

{\flushleft\textbf{Effectiveness of the agent workflow}.}
As shown in \Cref{Tab:GlobalLocal}, Global-only restoration may leave local degradations unresolved, while Local-only restoration lacks global context for widespread degradations.
Combining global restoration with selective local refinement, GoLoIR achieves higher PSNR and SSIM than either workflow.
Compared with Local-to-Global, GoLoIR improves PSNR by 1.06 dB, with higher SSIM and MUSIQ and comparable LPIPS.
This suggests that global-first restoration better addresses residual degradations, whereas reversing the order may weaken local refinements.
These results further demonstrate the importance of restoration order and spatial-scale coordination when balancing restoration fidelity and perceptual quality.

\vspace{-3mm}
{\flushleft\textbf{Effect of agent design and toolbox}.}
To examine agent design and toolbox effects, we evaluate GoLoIR with 4KAgent tools (GoLoIR*).
As shown in \Cref{Tab:ControlledToolbox}, GoLoIR* improves PSNR by 1.24 dB, SSIM by 0.0355, and MUSIQ by 2.56 points over 4KAgent, despite a higher LPIPS.
With the full toolbox, GoLoIR further improves PSNR by 2.09 dB and reduces LPIPS by 0.0929, achieving the best results across all metrics.
These results demonstrate that agent design improves restoration fidelity, while toolbox diversity further enhances overall image restoration quality.

\begin{table}[t]
\centering
\renewcommand\arraystretch{1.2}
\caption{Ablation study of different image restoration workflows.}
\vspace{-3mm}
\resizebox{\columnwidth}{!}{
\begin{tabular}{l|cccc}
\toprule
Restoration workflow
& PSNR$\uparrow$
& SSIM$\uparrow$
& LPIPS$\downarrow$
& MUSIQ$\uparrow$ \\ \hline
Global-only
& \underline{20.4368} & \underline{0.6424} & 0.2464 & 74.9388 \\
Local-only
& 16.1326 & 0.5851 & 0.2550 & \underline{78.3360} \\
Local-to-Global
& 19.8595 & 0.6121 & \textbf{0.2271} & 77.8816 \\
\rowcolor{gray!20}
Global-to-Local (Ours)
& \textbf{20.9169} & \textbf{0.6434} & \underline{0.2292} & \textbf{78.4152} \\
\bottomrule
\end{tabular}
}
\vspace{-3mm}
\label{Tab:GlobalLocal}
\end{table}

%-------------------------------------------------------
\begin{table}[t]
\centering
\renewcommand\arraystretch{1.2}
\caption{Controlled comparison of agent designs and toolboxes.}
\vspace{-3mm}
\resizebox{\columnwidth}{!}{
\begin{tabular}{ll|cccc}
\toprule
Agent
& Toolbox
& PSNR$\uparrow$
& SSIM$\uparrow$
& LPIPS$\downarrow$
& MUSIQ$\uparrow$ \\ \hline

4KAgent~\cite{4KAgent}
& 4KAgent
& 17.5805 & 0.5629 & \underline{0.2508} & 75.0700 \\

GoLoIR*
& 4KAgent
& \underline{18.8251} & \underline{0.5984} & 0.3221 & \underline{77.6284}  \\

\rowcolor{gray!20}
GoLoIR (Ours)
& GoLoIR
& \textbf{20.9169} & \textbf{0.6434} & \textbf{0.2292} & \textbf{78.4152} \\

\bottomrule
\end{tabular}
}
\vspace{-3mm}
\label{Tab:ControlledToolbox}
\end{table}
%-------------------------------------------------------

%-------------------------------------------------------------------------
\begin{figure}[t]
    \centering
    \begin{subfigure}{0.24\linewidth}
        \centering
        \includegraphics[width=\linewidth]{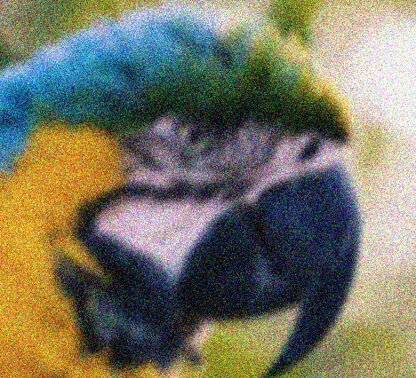}
        \caption{LQ}
    \end{subfigure}
    \begin{subfigure}{0.24\linewidth}
        \centering
        \includegraphics[width=\linewidth]{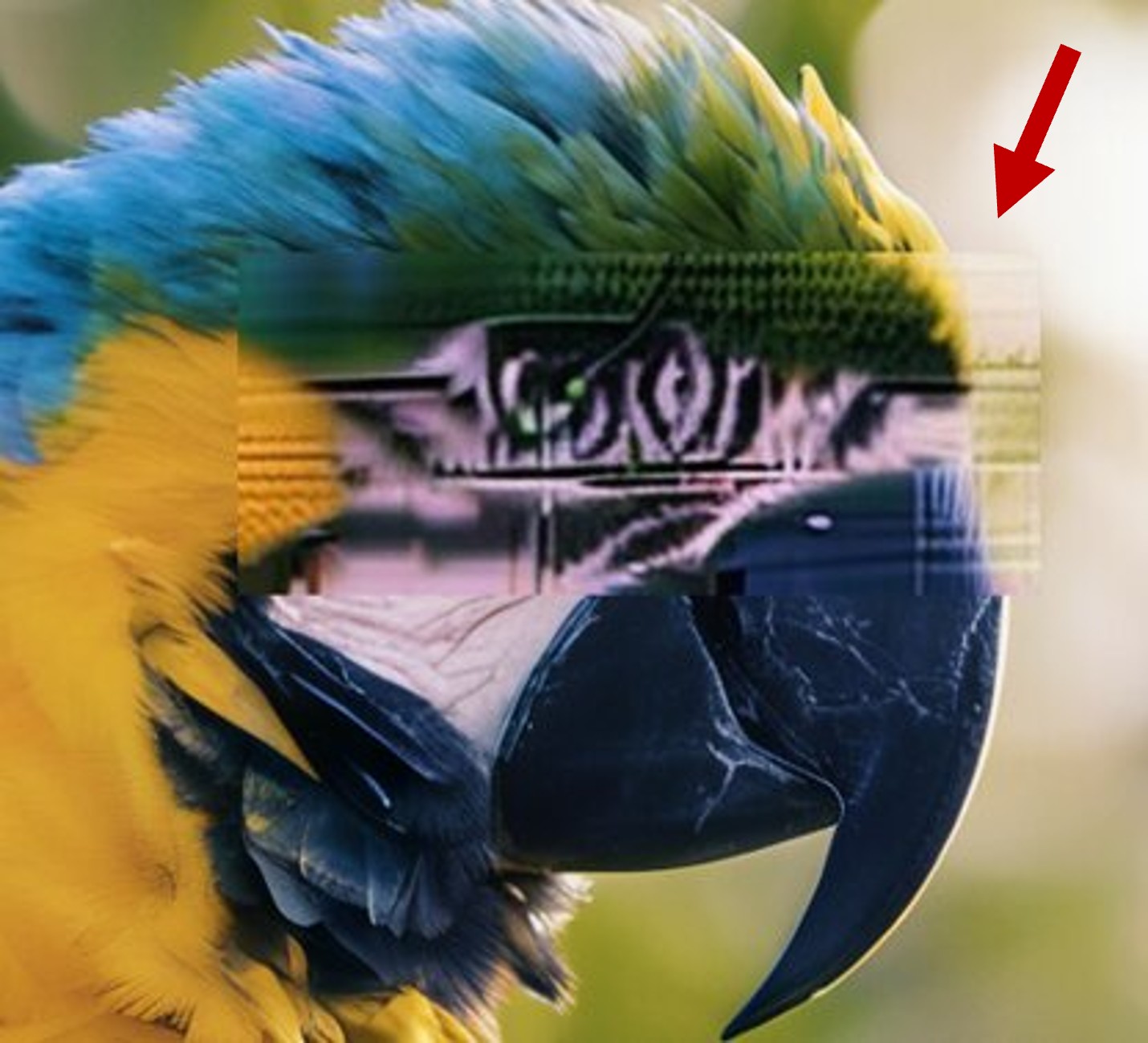}
        \caption{w/o O\&F}
    \end{subfigure}
    \begin{subfigure}{0.24\linewidth}
        \centering
        \includegraphics[width=\linewidth]{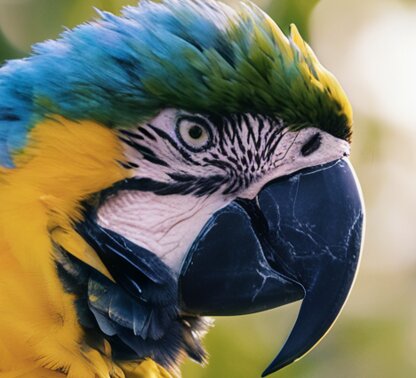}
        \caption{Ours}
    \end{subfigure}
    \begin{subfigure}{0.24\linewidth}
        \centering
        \includegraphics[width=\linewidth]{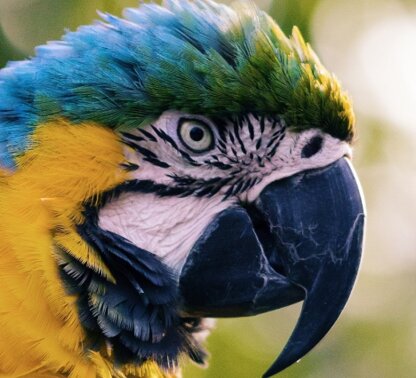}
        \caption{HQ}
    \end{subfigure}
    \vspace{-3mm}
    \caption{Effects of patch ordering (O) and soft fusion (F). Without both, patch paste-back causes structural artifacts and visible seams, while ours preserves details and smooth boundaries.}
    \label{fig:local}
    \vspace{-5mm}
\end{figure}
%-------------------------------------------------------------------------

\vspace{-3mm}

{\flushleft\textbf{Effect of patch ordering and fusion}.}
We further investigate the effects of patch ordering and soft fusion during local patch integration.
As illustrated in Figure~\ref{fig:local}, without patch ordering, suboptimal patches may be pasted back into the image, introducing artifacts and degrading local restoration quality and possibly affecting the final result.
Without soft fusion, directly pasting refined patches produces noticeable boundaries and abrupt transitions between refined regions and their surroundings.
These findings underscore the importance of restoration order and spatial-scale coordination in balancing restoration fidelity and perceptual quality.

\vspace{-3mm}

{\flushleft\textbf{Effectiveness of mixture-of-skills}.}
\Cref{Tab:SkillAblation} compares four restoration strategies, including random ordering, human expert guidance, skill-based composition, and skill evolution.
Compared with random ordering, skill-based composition improves PSNR by 3.68 dB and MUSIQ by 2.31 points, while achieving comparable performance to human expert guidance in PSNR and SSIM.
Furthermore, incorporating closed-loop skill evolution improves PSNR by 0.64 dB, SSIM by 0.0239, and MUSIQ by 1.76 points over skill composition alone.
These results highlight the benefits of state-guided skill composition and feedback-driven evolution in improving image  restoration decisions.

\begin{figure}[t]
    \centering
    \begin{subfigure}{0.47\linewidth}
        \centering
        \includegraphics[width=\linewidth]{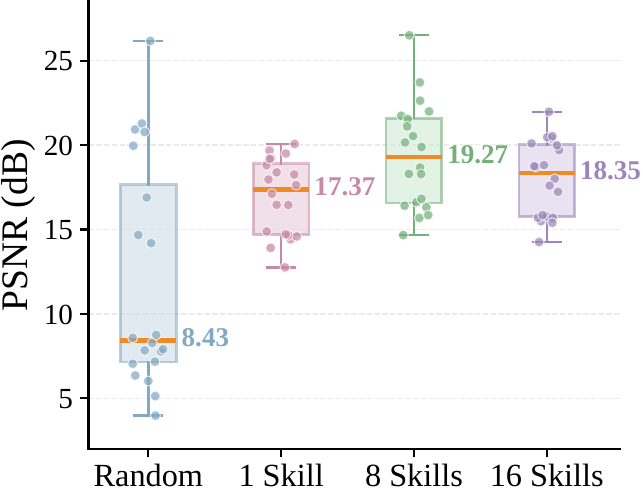}
        \caption{Effect of skill count}
        \label{fig:skill_count}
    \end{subfigure}\hfill
    \begin{subfigure}{0.49\linewidth}
        \centering
        \includegraphics[width=\linewidth]{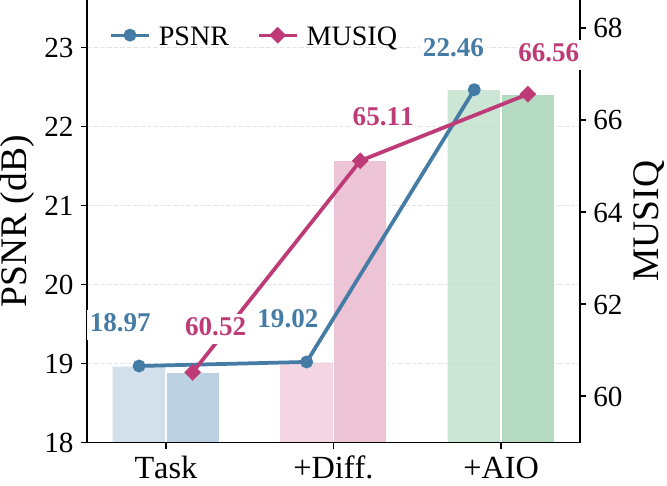}
        \caption{Effect of tool categories}
        \label{fig:tool_type}
    \end{subfigure}
    \vspace{-3mm}
    \caption{Ablation study of skill granularity and tool categories.}
    \label{fig:7}
    \vspace{-4mm}
\end{figure}

\vspace{-2mm}
{\flushleft\textbf{Effect of skill organization and granularity}.}
We further investigate the impact of skill granularity on restoration performance in \Cref{fig:7}\subref{fig:skill_count}.
Compared with the random baseline (8.43 dB), organizing restoration experiences into a single skill improves PSNR to 17.37 dB, while increasing the number of skills to eight further improves it to 19.27 dB.
This suggests that moderate specialization better captures distinct degradation patterns.
However, expanding to 16 skills reduces PSNR to 18.35 dB, suggesting that overly fine-grained skills may fragment restoration experiences and complicate skill selection.
These observations highlight the importance of balancing skill diversity and granularity rather than simply expanding the skill library.

%-------------------------------------------------------------------------
\begin{table}[t]
\centering
\renewcommand\arraystretch{1.2}
\caption{Ablation study on skill composition and evolution.}
\vspace{-3mm}
\resizebox{\columnwidth}{!}{
\begin{tabular}{cccc|ccc}
\toprule
Random Order& Human Expert & Skill & Evolution
& PSNR$\uparrow$
& SSIM$\uparrow$
& MUSIQ$\uparrow$ \\ \hline
$\checkmark$ & $\times$ & $\times$ & $\times$
& 18.9745 & 0.6857 & 57.8956  \\
$\times$ & $\checkmark$ & $\times$ & $\times$
& 22.5733 & \underline{0.7298} & 58.4119  \\
$\times$ & $\times$ & $\checkmark$ & $\times$
& \underline{22.6495} & 0.7260 & \underline{60.2102}  \\
\rowcolor{gray!20}
$\times$ & $\times$ & $\checkmark$ & $\checkmark$
& \textbf{23.2896} & \textbf{0.7499} & \textbf{61.9677}  \\
\bottomrule
\end{tabular}
}
\vspace{-3mm}
\label{Tab:SkillAblation}
\end{table}
%-------------------------------------------------------------------------

%-------------------------------------------------------------------------
%-------------------------------------------------------------------------

\vspace{-3mm}

{\flushleft\textbf{Discussion on restoration tools}.}
As shown in Table~\ref{Tab:ToolTypes}, existing agents primarily rely on task-specific and diffusion-based tools, while GoLoIR further incorporates all-in-one models~\cite{li2025foundir,chen2026foundir}, achieving higher MUSIQ with lower runtime than 4KAgent.
\Cref{fig:7}\subref{fig:tool_type} further evaluates the impact of different tool categories.
Introducing diffusion-based tools improves MUSIQ by 4.59 points, while further incorporating all-in-one models increases PSNR by 3.45 dB and MUSIQ by 1.45 points.
These results highlight the complementary benefits of diverse restoration tools in handling mixed degradations.
Moreover, our toolbox supports flexible integration of new restoration tools without modifying the core agent workflow, improving its adaptability.

\vspace{-2mm}
\section{Conclusion}
\label{sec:conclusion}
\vspace{-2mm}
We presented GoLoIR, an image restoration agent integrating a global-to-local workflow with closed-loop mixture-of-skills evolution.
By reassessing residual degradations after global restoration, GoLoIR selectively refines affected regions while preserving restored content.
Graph-structured skills are selected and composed to guide tool invocation, while execution feedback updates skills and their relationships.
Experiments on public benchmarks and real-world scenarios demonstrate GoLoIR's effectiveness in restoring images with complex coupled degradations.

\vspace{-2mm}

{
    \small
    \bibliographystyle{ieeenat_fullname}
    \bibliography{main}
}

% WARNING: do not forget to delete the supplementary pages from your submission 
% \input{sec/X_suppl}

\end{document}